\documentclass[10pt,twocolumn,letterpaper]{article}

\usepackage[pagenumbers]{cvpr} % To force page numbers, e.g. for an arXiv version
\usepackage{xcolor}

\providecommand{\exlabel}[1]{{\normalfont\rmfamily\small\bfseries #1}\par\vspace{1pt}}
\providecommand{\exitem}[1]{\par\hangindent=2.4em\hangafter=1\makebox[2.4em][l]{#1}}

\usepackage[breakable,skins]{tcolorbox}
\usepackage{fvextra}
\usepackage{needspace}
\DeclareUnicodeCharacter{2190}{\ensuremath{\leftarrow}}   % ←
\DeclareUnicodeCharacter{2192}{\ensuremath{\rightarrow}}  % →
\DeclareUnicodeCharacter{2260}{\ensuremath{\neq}}         % ≠
\definecolor{promptbg}{HTML}{EEF4FB}     % light blue background
\definecolor{prompttitle}{HTML}{DCE8F6}  % slightly darker title bar
\definecolor{promptframe}{HTML}{7A9CC6}  % blue-gray frame
\newtcolorbox{promptbox}[2]{%
  enhanced, breakable, rounded corners, arc=5pt,
  colback=promptbg, colframe=promptframe, boxrule=0.35pt,
  left=8pt, right=8pt, top=4pt, bottom=6pt,
  colbacktitle=prompttitle, coltitle=black,
  fonttitle=\normalfont\small\bfseries, titlerule=0.25pt,
  title={#1\hfill{\normalfont\footnotesize #2}},
  title after break={#1 (continued)\hfill{\normalfont\footnotesize #2}},
  code={\par\needspace{10\baselineskip}},   % do not start a box in the last ~10 lines of a page
  beforeafter skip=12pt,                    % space between consecutive boxes
}
\begingroup
\catcode`\'=\active \catcode`\`=\active
\gdef\PromptQuotes{\def'{\textquotesingle}\def`{\textasciigrave}}
\endgroup
\fvset{fontfamily=courier, fontsize=\footnotesize, breaklines=true,
  formatcom=\fontencoding{T1}\selectfont,
  codes={\PromptQuotes},
  breaksymbolleft={}, breakindent=1.5em}
\definecolor{examplebg}{HTML}{FBF5E9}     % light cream-tan background
\definecolor{exampletitle}{HTML}{F2E6CC}  % slightly darker title bar
\definecolor{exampleframe}{HTML}{B89B6A}  % tan frame
\newtcolorbox{examplebox}[2]{%
  enhanced, rounded corners, arc=5pt,
  colback=examplebg, colframe=exampleframe, boxrule=0.35pt,
  left=7pt, right=7pt, top=4pt, bottom=5pt,
  colbacktitle=exampletitle, coltitle=black,
  fonttitle=\normalfont\rmfamily\footnotesize\bfseries, titlerule=0.25pt,
  title={#1\hfill{\normalfont\rmfamily\scriptsize #2}},
  before upper={\raggedright\setlength{\parindent}{0pt}\setlength{\parskip}{0.5pt}%
    \fontencoding{T1}\fontfamily{pcr}\fontsize{6.7}{7.9}\selectfont},
}
\usepackage{multirow}

\definecolor{cvprblue}{rgb}{0.21,0.49,0.74}
\usepackage[pagebackref,breaklinks,colorlinks,allcolors=cvprblue]{hyperref}
\usepackage[table]{xcolor}

\def\confName{CVPR}
\def\confYear{2027}

\title{DroidForge: An Agentic Framework to Generate GUI Interaction Trajectories for Task Automation}

\author{Ngoc-Khai Hoang, Ngoc-Quan Pham, Pham Khanh Chi, Thi Vu, Manh Luong, \\
Hung Bui, Dinh Phung, Fatih Porikli, Dat Quoc Nguyen\\
        Qualcomm AI Research\thanks{Qualcomm AI Research is an initiative of Qualcomm Technologies, Inc. Thi Vu contributed to this work only during her time at Qualcomm AI Research; she is now at the University of Washington.} \\
        \texttt{\{khoangng, ngocquan, phmchi, datnq\}@qti.qualcomm.com}}

\begin{document}
\maketitle
\begin{abstract}

GUI agents powered by vision-language models offer a promising approach to automating tasks through graphical interfaces. Training these agents requires interaction trajectories, collected through either distillation or discovery. Yet before any trajectory can be generated, a task must be authored to define its objective. We introduce \textbf{DroidForge}, a source-code-informed agentic pipeline that automatically generates executable GUI tasks with valid initial states, golden states, and programmatic completion checks. DroidForge refines each task through iterative validation and repair, without relying on existing task templates or search. Using its own cloud-based agentic system, DroidForge then executes the generated tasks and collects successful interaction trajectories, producing \textbf{DroidCorpus}, which contains over 2,400 tasks across 116 open-source Android applications. Training on DroidCorpus improves all evaluated small Qwen3-VL and Qwen3.5 backbones, achieving state-of-the-art performance on AndroidWorld (87.1\%) and reaching 44.8\% success on MobileWorld under GUI-only evaluation.

\end{abstract}

\section{Introduction}
\label{sec:intro}

Mobile GUI agents translate natural-language goals into sequences of grounded interactions with stateful applications~\cite{nguyenGUIAgentsSurvey2025}. Advances in vision-language models~\cite{baiQwen3VLTechnicalReport2025,wang2025internvl35advancingopensourcemultimodal,qiu2026designqwen38nextarchitectureevaluation} have substantially improved visual grounding~\cite{chenUIInsEnhancingGUI2025} and task automation~\cite{wangUITARS2TechnicalReport2025,qin2025uitarspioneeringautomatedgui,zhou2026qwenuiagenttechnicalreportnextgeneration,venusteam2026uivenus2technicalreport,ye2025mobileagentv3fundamentalagentsgui,cao2026xiaomigui0technicalreport}. Yet training new agents still requires interaction trajectories with meaningful goals and reliable completion signals~\cite{yan2026openmobile2buildingversatilemobile,chengOpenMobileBuildingOpen2026}, which are especially valuable for distilling large agentic systems into smaller deployable models~\cite{shao2024deepseekmathpushinglimitsmathematical,wang2026nemotroncascadescalingcascadedreinforcement}. Collecting such trajectories first requires executable tasks with verifiable outcomes, making automatic task construction key to scalable GUI-agent training. A useful task must express a meaningful user goal, be supported by the application's functionality, start from a valid initial state, and have a reliably verifiable outcome. A diverse set of such tasks exposes agents to a wide range of application capabilities. However, identifying suitable goals, preparing application states, and defining completion checks typically require detailed knowledge of application behavior. This raises a key question: how can we automatically construct diverse, executable, and verifiable tasks from application functionality?

Recent work scales GUI-agent training data in several ways: synthesizing trajectories from application manuals, expert annotations, or existing datasets~\cite{zhouMAIUITechnicalReport2025,venusteam2026uivenus2technicalreport,veuns-teamUIVenus15TechnicalReport2026}; reconstructing environments from existing experience~\cite{tang2026phoneworld,wang2026trace2world}; predicting interface transitions through rendering~\cite{zheng2026code2worldguiworldmodel}; synthesizing lightweight environments for reinforcement learning~\cite{cao2026guigenesisautomatedsynthesisefficient}; and diversifying existing task templates with large language models~\cite{xuMobileRLOnlineAgentic2025,linUIVoyagerSelfEvolvingGUI2026,chengOpenMobileBuildingOpen2026}. These approaches largely build on existing tasks, trajectories, or templates. Constructing new tasks grounded in application functionality, each with a valid initial state and a reliable completion check, remains an open challenge.

Benchmarks such as AndroidWorld~\cite{rawles2025androidworld} and MobileWorld~\cite{kong2026mobileworld} address this through manual task design, combining knowledge of application behavior with task initialization and programmatic evaluation. This yields controlled starting conditions and reliable completion checks but requires substantial application-specific effort. Coding agents~\cite{gandhi2026endlessterminalsscalingrl,yang2024sweagent,jain2025regym} offer a promising way to automate this process: they can inspect application implementations, generate code, and debug using execution feedback~\cite{yang2024sweagent,wang2026cuagymscalingverifiabletraining}. The key opportunity is to connect these capabilities into a systematic framework that identifies meaningful user goals, constructs executable tasks with valid initial states and completion checks, and collects verified interaction trajectories.

We introduce \textbf{DroidForge}, an agentic pipeline that automates source-code-informed task authoring and data generation for mobile GUI agents. DroidForge builds on two complementary resources. First, open-source Android applications provide the implementation knowledge needed to construct executable and programmatically verifiable tasks. Second, an LLM-powered agentic system automates the application-specific work traditionally performed by human task authors. DroidForge  executes the generated tasks with its own cloud-based GUI-agent system and collects successful interaction trajectories for training smaller GUI agents.

The resulting trajectory corpus, \textbf{DroidCorpus}, spans 116 open-source Android applications drawn from existing benchmarks and F-Droid\footnote{\url{https://f-droid.org/}} and contains over 2,400 tasks instantiated by DroidForge. Training on DroidCorpus consistently improves all evaluated Qwen3-VL and Qwen3.5 backbones on Android task-automation benchmarks. On AndroidWorld~\cite{rawles2025androidworld}, the success rate increases from 36.4\% to 75.9\% for Qwen3-VL-2B and from 57.8\% to 87.1\% for Qwen3.5-9B, achieving state-of-the-art performance among VLM-based GUI agents. Notably, our 9B agent surpasses the reported 84.5\% success rate of Qwen3.8-Flash-Next, a model with over 100B total parameters~\cite{qiu2026designqwen38nextarchitectureevaluation}. On MobileWorld~\cite{kong2026mobileworld}, training also improves all evaluated backbones, reaching a 44.8\% success rate under GUI-only evaluation, even though DroidCorpus covers only 7 of its applications. 

In summary, our contributions are: (I) \textbf{Automated and verifiable GUI task construction:} We introduce \textbf{DroidForge}, a source-code-informed agentic pipeline that automatically generates executable GUI tasks with valid initial states, golden states, and programmatic completion checks through iterative validation and repair.  (II) \textbf{Scalable GUI interaction data generation:} DroidForge develops a cloud-based agentic system to collect successful interaction trajectories, producing \textbf{DroidCorpus} with over 2,400 tasks across 116 open-source Android applications. (III) \textbf{Strong GUI-agent performance:} Training on DroidCorpus improves all evaluated Qwen3-VL and Qwen3.5 small backbones, achieving state-of-the-art performance on AndroidWorld (87.1\%) and reaching 44.8\% success on MobileWorld under GUI-only evaluation.

 % . 
 %  \newpage 
 %   . 

\section{Related work}
\label{related_works}

Mobile GUI agents are systems powered by vision-language models that translate natural-language instructions into actions on mobile devices. At each step, an agent observes the current screenshot and predicts an action, such as tapping, swiping, or entering text. The action is executed on the device, and the resulting screenshot informs the next decision, forming a turn-by-turn interaction loop~\cite{nguyenGUIAgentsSurvey2025}. The difficulty of collecting training data is overall the main obstacle to obtain a capable GUI Agent~\cite{shao2026hats,tang2026gui}.

\medskip \noindent\textbf{Training on Benchmark Tasks and Apps.} Collecting human demonstrations for mobile GUI agents is costly, particularly when each task requires a reproducible initial state and a reliable completion check. Existing benchmark templates offer a practical way to scale collection by reusing task initialization and evaluation procedures. For example, changing the recipient and message in AndroidWorld's \texttt{SimpleSmsSend} produces a new instance of the same task~\cite{rawles2025androidworld}. MobileRL follows this approach to construct 2,000 training tasks, excluding instances whose inputs and initial states both match the test set~\cite{xuMobileRLOnlineAgentic2025}. UI-Voyager similarly trains on more than 7,000 AndroidWorld-derived tasks~\cite{linUIVoyagerSelfEvolvingGUI2026}, while $K^2$-Agent collects demonstrations of AndroidWorld task types to construct its planner's knowledge base and train its executor~\cite{wu2026k2agentcoevolvingknowwhatknowhow}. These approaches provide substantial training experience for benchmark workflows: MobileRL-9B, for example, reports an AndroidWorld success rate of 80.2\%~\cite{xuMobileRLOnlineAgentic2025}. When training and evaluation share task templates, however, the evaluation measures performance on new instances of familiar task structures. Generalization to unseen task structures remains a separate question~\cite{guGeneralizationOnlineReinforcement2026}.

Exploration-based methods can expand task coverage within benchmark applications. AutoPlay proposes tasks from exploration trajectories, while MobileForge uses screenshots and application metadata to guide exploration before generating tasks from the resulting trajectories~\cite{ ramrakhya2025scalingsynthetictaskgeneration, liuMobileForgeAnnotationFreeAdaptation2026}. OpenMobile also generates instructions from application exploration. In its released pipeline, the corresponding AndroidWorld task initializes the emulator, while the generated instruction specifies the execution goal~\cite{chengOpenMobileBuildingOpen2026}. OpenMobile-8B and ForgeOwl-8B report AndroidWorld success rates of 64.7\% and 67.2\%, respectively~\cite{ chengOpenMobileBuildingOpen2026, liuMobileForgeAnnotationFreeAdaptation2026}. Importantly, instruction-level differences do not necessarily establish differences in the underlying task structure. OpenMobile reports that 3.5\% of generated instructions exceed a cosine similarity of 0.7 to AndroidWorld test instructions. Yet one pair with a similarity of 0.631 describes the same operation of sending a text message, with different recipients and message content~\cite{chengOpenMobileBuildingOpen2026}. This illustrates why instruction similarity alone does not establish task-template separation. More broadly, training on benchmark applications provides experience with their interfaces, whereas transfer to unfamiliar applications requires a separate evaluation.

\begin{figure*}[!t]
    \centering
    \includegraphics[width=1\linewidth]{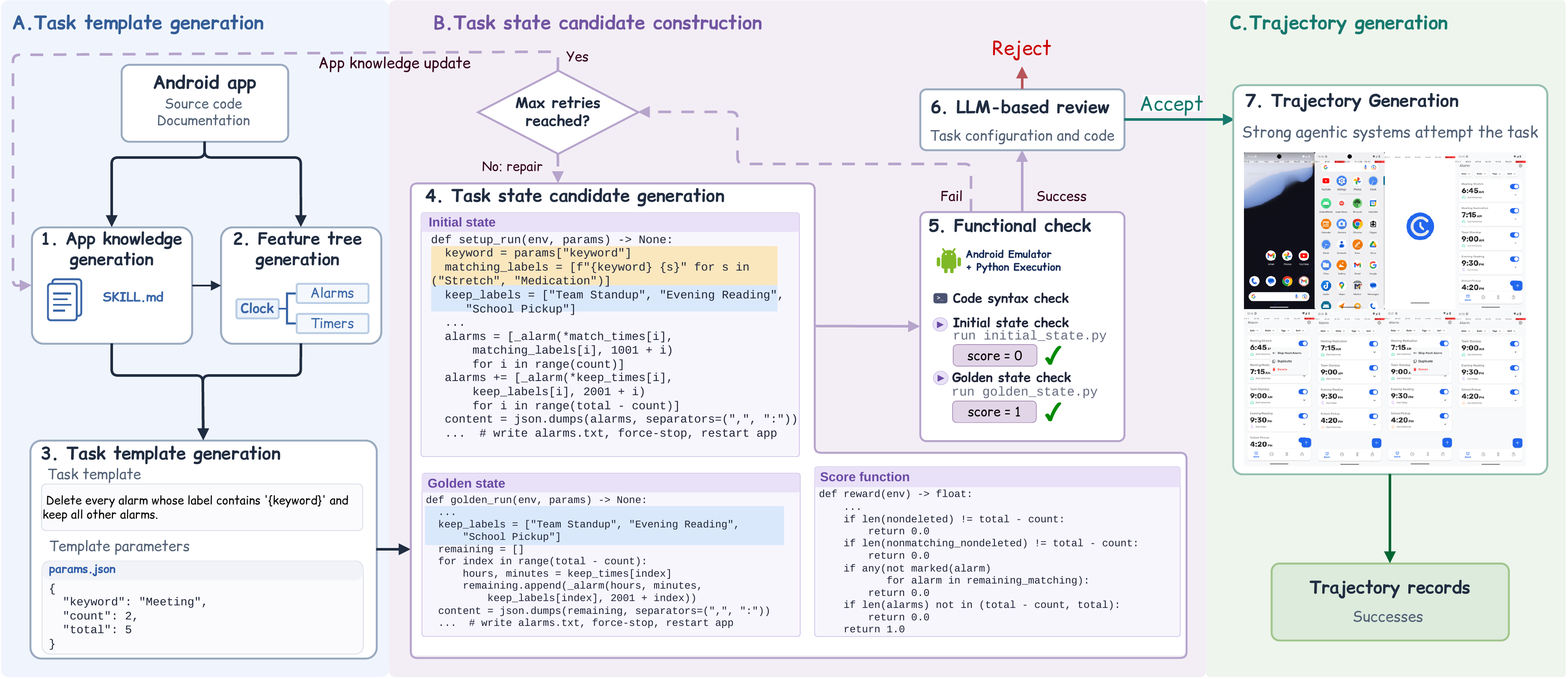}
    \caption{\textbf{Overview of our DroidForge pipeline.} (A)~\textit{Task Template Generation} analyzes an Android app's source code and available documentation to produce application knowledge and a feature tree. These representations guide the generation of parameterized task templates. (B)~\textit{Task State Candidate Construction} constructs each candidate from an initial state, a golden state, and a score function. Functional-check failures trigger repair and retry; candidates that exhaust the retry budget are rejected. An LLM then reviews each passing candidate's task configuration and code to accept or reject it. (C)~\textit{Trajectory Generation} uses strong agentic systems to execute accepted tasks and retains only trajectories that pass evaluation.}
    \label{fig:datagen_pipeline}
\end{figure*}

\medskip \noindent\textbf{Transfer from External Apps.} Training on applications outside AndroidWorld provides a complementary setting for studying cross-application transfer. GUI0 collects interaction traces from Android SuperApps and reports 64.0\% success on AndroidWorld using Qwen2.5-VL-32B~\cite{wang-etal-2026-gui0}. Trace2World reconstructs training environments from interaction traces of commercial applications and reports 63.2\% success on the full 116-task AndroidWorld suite, using one attempt per task~\cite{wang2026trace2world}. These results demonstrate transfer from external applications under their respective evaluation settings, although differences in models, training data, and evaluation protocols preclude attributing performance differences solely to application or template overlap. Both approaches build on collected interaction traces. For applications with accessible source code, a complementary direction is to automate task authoring directly from the implementation, jointly constructing executable tasks, reproducible initial states, and programmatic completion checks. DroidForge investigates this source-code-informed approach to training-data generation.

\medskip \noindent\textbf{Verifiable Task Generation.}
Our approach is most relevant to CUA-Gym~\cite{wang2026cuagymscalingverifiabletraining} which combines the agentic task construction with the synthesis of mock-web applications using coding agents. In contrast, DroidForge focuses on authoring tasks directly from the source code of existing Android applications.

\section{Our DroidForge framework}
\label{sec:method}

In this section, we present DroidForge, a source-code-driven pipeline that generates task-automation trajectories to train GUI agents. As illustrated in Figure~\ref{fig:datagen_pipeline}, the pipeline has three components. First, \textit{Task Template Generation} (\S\ref{sec:task_generation}) extracts application knowledge and a feature tree from open-source Android implementations to generate grounded, parameterized task templates. Next, \textit{Task State Candidate Construction} (\S\ref{sec:task-state-cand}) instantiates these templates into concrete task states and verifies that each is valid and executable. Finally, \textit{Trajectory Generation} (\S\ref{sec:trajectory_generation}) uses LLM-based agents to execute the validated tasks and retains successful trajectories for training.  We use GPT-5.6 Luna for all LLM agents in the first two components (\S\ref{sec:task_generation} and \S\ref{sec:task-state-cand}) of DroidForge and GPT-5.5 for \textit{Trajectory generation}.

\subsection{Task Template Generation}
\label{sec:task_generation}

This component comprises three sequential modules. \textit{Application Knowledge Generation} analyzes the application's source code to recover how its data is stored, read, and modified, and records these findings in a \texttt{SKILL.md} file. \textit{Feature Tree Generation} uses this knowledge to organize the application's GUI-accessible operations into a hierarchy that links each operation to its relevant data fields. \textit{Task Template Generation} then combines both to produce task templates, each specifying an intended outcome, its parameters, and the conditions for completeness.

\medskip \noindent\textbf{Application Knowledge Generation.} 
Generating executable tasks requires understanding how an application stores and manages data. This module employs an LLM agent to analyze the application's source code and available documentation, inspecting database schemas, content providers, files, preferences, and the implementations that accesses or modifies them. From this analysis, it extracts where data is stored, what each field means and which values are valid, and how the data can be read and modified. These findings, together with source-code references, are compiled into a \texttt{SKILL.md} file that guides the subsequent feature tree and task template generation. 
For example, the application knowledge for the ``Clock'' app describes how alarm settings (\eg, time, repetition, and enabled status) are represented, inspected, and modified, as shown in the supplementary material.

\medskip \noindent\textbf{Feature Tree Generation.} This module employs an LLM agent to organize the application's GUI-accessible operations into hierarchical categories, using the extracted application knowledge and any available application documentation. Each leaf represents a specific operation (\eg, renaming a file) and records where it is accessed in the interface, the relevant source-code references, and, when available, the associated application-data fields documented in \texttt{SKILL.md}. The tree guides task template generation by identifying individual operations and related features that can be combined into tasks. The field associations further support task-state construction and success verification by linking each operation to the relevant application data. Operations without recorded field associations are marked separately. For Clock, the tree groups features under alarms and timers, as illustrated in Fig.~\ref{fig:datagen_pipeline}. The tree is stored in JSON format. We provide an example in the supplementary material.

\medskip \noindent\textbf{Task Template Generation.}
This module employs an LLM
agent to combine the application knowledge and feature tree to generate task templates. Each template defines an intended outcome,
variable parameters (Fig.~\ref{fig:datagen_pipeline}), a procedure for generating their values, and a summary of the application-data conditions used to verify completion. The executing agent determines the GUI steps needed to achieve the outcome. In the running Clock example, the goal is to delete every alarm whose label contains a specified keyword while preserving all other alarms.

For single-app tasks, template generation proceeds in three passes. The first pass covers individual features associated with stored application data (\eg, adding or deleting an entry). The second pass fills gaps in the initial templates by covering omitted features and underrepresented difficulty levels or task types, including question-answering tasks that inspect application data without modifying it. The third pass combines two or three related features, preferably from the same category of the feature tree, into multi-step tasks that require several operations toward a shared user goal rather than exercising each feature in isolation. For example, a task might require creating an album and moving selected images into it, combining album creation with file organization. This pass extends coverage from individual operations to multi-feature workflows.

For multi-app tasks, the LLM agent examines the feature trees and application knowledge of every pair of available apps to find pairs that can serve a shared user goal. A pair is viable if a source feature in one app provides information or produces an artifact that a destination feature in the other app can use. 
Each directed source-destination app pair is assigned a compatibility score using the criteria in the supplementary material. The criteria are defined by the LLM agent based on the apps' capability descriptions and associated application-data fields, capturing whether the source exposes transferable content (\eg, notes, events, or media files), whether the destination supports relevant actions, and whether the two apps share compatible content types.Scores range from 0 to 11; only pairs scoring above 5 are retained for multi-app task generation. For each selected pair, the agent proposes a task whose outcome in the destination app depends on content from the source app, rather than simply combining unrelated operations across apps. For example, a task template may ask a GUI agent to read a meeting brief in Joplin, a note-taking app, and create a corresponding event in Etar, a calendar app, using the time, location, and reminder specified in the note. Other templates may involve transferring selected records between apps or importing an artifact produced by another app. Each template specifies how the source content determines the required destination outcome, along with the success conditions. Note that those compatibility criteria identify candidate multi-app tasks but do not guarantee their executability; executability is established during the subsequent Task State Candidate Construction stage (\S\ref{sec:task-state-cand}) through state construction and validation.

For both single-app and multi-app tasks, the LLM agent checks the generated templates for four issues: mismatches between instruction placeholders and parameter definitions, invalid parameters, duplicate identifiers, and repeated templates. \textbf{Notably, all candidate templates are derived solely from application source code and available documentation, without relying on existing benchmark templates~\cite{kong2026mobileworld} as inputs or seeds.}

\subsection{Task State Candidate Construction}
\label{sec:task-state-cand}

Given a task template, this component converts it into a validated, executable task through three stages. \textit{Task State Candidate Generation} generates the initial state, golden state, and score function required to instantiate the task on an Android emulator. \textit{Execution-Guided Refinement with Functional Check} iteratively executes and refines these generated task artifacts until all functional checks pass. \textit{LLM-Based Review} verifies that the resulting executable task faithfully captures the intended task requirements.

\medskip \noindent\textbf{Task State Candidate Generation.} The generated task templates describe achievable outcomes within an application's capabilities but do not yet provide an executable environment for task execution and evaluation. Following the task initialization and evaluation design of existing emulation-based benchmarks~\cite{rawles2025androidworld,kong2026mobileworld}, we instantiate each template as an executable task in the emulator. Each task consists of three elements: an\textit{ initial state} that defines the starting conditions, a \textit{golden state} that represents a reference outcome satisfying the instruction, and a \textit{score function} that inspects application data to evaluate task completion. For example, the initial state required for a ``Delete the specified alarm" must be the existence of such alarm in the app database. Using the application knowledge, this module employs a code-generation agent that generates Python implementations of these elements, which are then validated.

\underline{Initial and golden states for single app tasks.} 
For each task instance, the generated code constructs an initial state $s_{\mathrm{init}}$ and a golden state $s_{\mathrm{gold}}$ by directly modifying the application's internal data, without interacting with the GUI. These states represent internal application data rather than screenshots: $s_{\mathrm{init}}$ defines the starting conditions for task execution, while $s_{\mathrm{gold}}$ represents a reference outcome that satisfies the instruction. For example, for the alarm-deletion task, $s_{\mathrm{init}}$ contains two alarms whose labels contain ``Meeting'' and three non-matching alarms. The golden state $s_{\mathrm{gold}}$ removes the matching alarms while preserving the other three
(shown in the supplementary material).

\underline{Initial and golden states for multi-app tasks.} As in single-app tasks, the setup code instantiates each task template and directly populates the stored data of both apps. For multi-app tasks, $s_{\mathrm{init}}$ and $s_{\mathrm{gold}}$ jointly specify the states of the source and destination apps. The instruction identifies both apps and specifies the task goal, while the information needed to complete the task (\eg, an event's time and location) is provided through the source app for the agent to retrieve. Additional values required for state construction and verification are omitted from the instruction. 
Both the initial and golden states are generated consistently from the same instantiated task parameters. In the initial state $s_{\mathrm{init}}$, the source app contains the task-relevant information, stored as a structured record such as a note or file, together with unrelated items. The destination app contains any required container (\eg, a calendar or list) and existing entries, but not the target content that the agent must create or update using the source information. The golden state $s_{\mathrm{gold}}$ specifies a reference outcome that satisfies the task while preserving the source data and unrelated records as required. Depending on the task, the destination outcome may involve matching specified fields, creating records corresponding only to source records that satisfy a selection rule, or creating a file or media item whose contents match the task goal.

\underline{Score function.} 
A separate code-generation agent generates the score function from the task template and application knowledge, without access to the code used to construct the initial and golden states. This separation reduces coupling between state construction and evaluation, grounding the score function in the task requirements rather than their implementation. For single-app tasks that modify application data, the score function inspects the resulting internal state and returns a score in $[0,1]$, with full credit awarded only when all required conditions are satisfied. For example, full credit for the alarm-deletion task requires deleting both alarms whose labels contain ``Meeting'' while preserving the
three non-matching alarms. For multi-app tasks, the score function inspects the stored data of both apps to verify that the destination outcome is consistent with the target source record or artifact. Full credit additionally requires the specified relationships, source-preservation requirements, and uniqueness constraints to hold. For question-answering tasks, the score function instead compares the agent's response against a reference answer derived from application data.

\begin{figure*}[!t]
    \centering
    \includegraphics[width=1.0\linewidth]{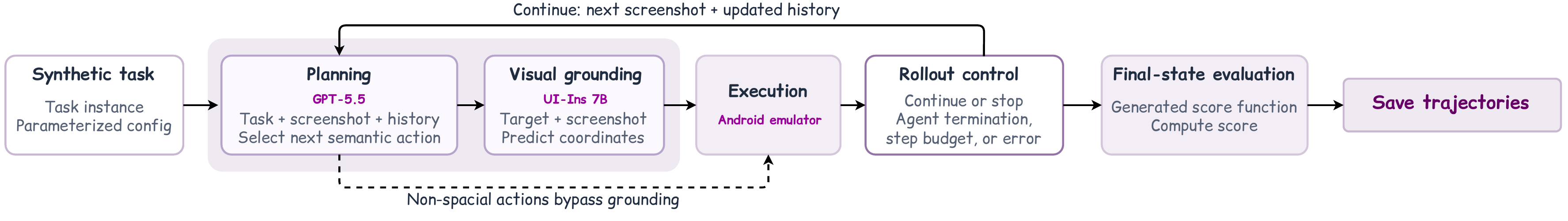}
    \caption{Overview of the trajectory generation pipeline. Given a synthetic task (a parameterized task instance), the planner (GPT-5.5) uses the task, the current screenshot, and the history of previous thoughts and semantic actions to select the next semantic action. The grounding model (UI-Ins 7B) maps the action target to screen coordinates; non-spatial actions skip grounding. Actions are executed on an Android emulator until the agent terminates, the step budget is reached, or an error occurs. A generated score function then evaluates the final state, and the trajectory is saved. \emph{Example:} for the goal ``In the shopping list named `Weekend Groceries', delete both products `Milk' and `Bread'\,'', the planner's thought is ``Bread is expanded, but no per-item delete button is visible in the expanded details. I need to find the item action, likely via long-press/selecting the row or toolbar delete after selection.'' It then outputs the semantic action \emph{long press} with target ``Bread product row,'' which the grounding model resolves to a long press at coordinates $(x, y) = (138, 379)$.}
    \label{fig:agentic_pipeline}
\end{figure*}

\medskip \noindent\textbf{Execution-Guided Refinement with Functional Check.} 
Task implementation follows an iterative cycle of code generation, execution, and correction, performed by a coding agent with direct access to the emulator. After each round, the pipeline checks the generated code for syntax errors, executes the state-construction procedures, and evaluates the resulting states using the score function. For tasks that modify application data, a valid implementation must produce a score of $0$ for the initial state and $1$ for the golden state, with all procedures completing without execution errors. If any check fails, the corresponding errors and diagnostic feedback are returned to the coding agent, which revises the implementation for the next round. The process allows up to five rounds, including the initial attempt; tasks that still fail validation after the final round are rejected. 

\underline{Application knowledge update.} Tasks that remain invalid after exhausting the refinement budget are rejected, and their failure records are analyzed to determine whether the failure is task-specific or caused by missing or incorrect application knowledge. In the latter case, the relevant findings are recorded as ``bitter lessons'' in the application knowledge and used to improve subsequent task generation. For task-specific failures, the application knowledge remains unchanged, and the pipeline proceeds to generate a new task starting from task template generation.

\medskip \noindent\textbf{LLM-Based Review.} 
Implementations that pass the automated checks undergo an additional review by GPT-5.6 Luna, which serves as an LLM critic. The critic examines the task configuration and generated code to assess whether the instruction, state construction, and score function are mutually consistent and faithfully reflect the intended task. This review complements the execution-based checks, since passing the initial- and golden-state tests alone does not guarantee that the implementation correctly captures the task requirements.

\subsection{Trajectory Generation} 
\label{sec:trajectory_generation} 
% \todo{add description about history and a concrete example}
For each accepted task template, we synthesize a concrete task instance and execute it on an emulator using a rollout agent that performs iterative planning with GPT-5.5, visual grounding with UI-Ins 7B~\cite{chenUIInsEnhancingGUI2025}, and action execution (Fig.~\ref{fig:agentic_pipeline}). The resulting rollout trajectories are scored, and only the successful ones are retained for training downstream GUI agents.

\underline{Task initialization (Synthetic task).} For each accepted task template, we sample multiple parameter assignments (\eg, contact names or phone numbers) to instantiate concrete tasks. Before each execution attempt, the generated initial-state procedure initializes the required application data on the emulator. For multi-app tasks, it consistently initializes all participating applications from the same task parameters. Different parameter assignments provide variation in task content, while repeated attempts of the same task instance capture variation in agent execution.

\underline{Planning.} At each step, GPT-5.5 receives the instantiated task instruction, the current screenshot, and the history of previous thoughts and semantic actions. Based on the task goal and current UI state, GPT-5.5 produces a thought and predicts the next semantic action (\eg, clicking ``SUBMIT'' or selecting the ``Finance'' menu item). The rollout agent interacts with the application exclusively through the GUI, without direct access to persistent application data.

\underline{Visual Grounding.} If the predicted semantic action requires locating a target on the screen (\ie, a spatial action), UI-Ins 7B receives the semantic action and current screenshot and predicts the target coordinates required for execution. Non-spatial semantic actions (\eg, pressing a system button or waiting) bypass Visual Grounding and are passed directly to execution.

\underline{Execution.} The emulator executes the predicted semantic action using the grounded target coordinates when required, and returns an updated screenshot for the next planning step. To scale trajectory collection, multiple emulator workers execute different task instances concurrently while sharing the same model inference services. 
% In our implementation, 16--32 workers run in parallel, supported by vLLM services deployed on two GPUs.

\underline{Rollout control.} After each execution step, the rollout agent continues with the updated screenshot and text history or terminates the attempt. A rollout terminates when the agent signals completion, the action budget $B_q$ is exhausted, or an infrastructure error occurs. 

Here, $n_q$ denotes the estimated number of UI actions required to complete task $q$. The task-generation agent makes this estimate before rollout
execution, using the task goal and app-specific context to
anticipate the sequence of GUI actions needed for completion. Each tap, text-entry action, swipe, and Back-button press is counted separately, and the estimate covers the complete expected action sequence.
We set $B_q=\min\{60,\max\{18,3n_q\}\}$, tasks without a valid estimate receive a budget of 60 steps. The agent's termination decision does not indicate task success; success is evaluated separately by the generated score function. Each terminated rollout produces a trajectory $\tau=(o_0,a_0,o_1,a_1,\ldots,a_{T-1},o_T)$, where $o_t$ denotes the screenshot observation and $a_t$ the executed action at step $t$.

\underline{Final-state evaluation.} After the rollout terminates, the generated score function assesses whether the application data resulting from the rollout satisfies the task requirements represented by the golden state. The score function directly inspects the underlying application data. For multi-app tasks, it inspects the relevant data across all participating applications. For question-answering tasks, it additionally evaluates the submitted answer. We consider a rollout successful if the score function returns a score of 1 for it. We store only the trajectories of successful rollouts; rollouts that receive a lower score, including partially successful ones, are discarded.

\subsection{Our DroidCorpus}

\medskip \noindent\textbf{Application selection.} We first select the apps with publicly available source code from two existing mobile-agent benchmarks, AndroidWorld~\cite{rawles2025androidworld} and MobileWorld~\cite{kong2026mobileworld}. We select 19 AndroidWorld apps and 7 MobileWorld apps with
public source code, restricting the latter to apps that can run independently of the benchmark's server backends. \textbf{Recall that} our pipeline uses only each app's source code and its documentation when available. Every task is thus \emph{newly generated}, not taken from the benchmarks' task sets.

We also select apps from F-Droid, a public catalog of open-source Android apps, to broadly cover everyday mobile use. Starting from its full catalog of about 4,000 apps, we first remove categories unsuited to GUI tasks (\eg, games, theming, and developer tools), along with apps that are no longer maintained or lack public source code. We then use GPT-5.6-Luna to assign each remaining app to a two-level taxonomy with eight top-level mobile-use domains, each divided into subcategories: productivity and documents, communication, media, navigation and location, information and reading, lifestyle and finance, files and sync, and utilities and security. The same model also flags apps that are not end-user task apps or that require an account; we discard both. We also exclude apps already used in AndroidWorld or MobileWorld. To cover all domains evenly, we keep the most popular apps in each subcategory, ranked by repository stars. Next, we verify that each selected app installs successfully, and pin it to a specific release and the source commit that built it. Finally, we inspect each app's source code to catch any remaining apps that cannot be used without a network service or a login, and remove them. This process yields 90 apps from F-Droid.

 \medskip \noindent\textbf{Corpus composition.}

Running DroidForge on the selected apps produces \textbf{DroidCorpus}, which covers $19 + 7 + 90 = 116$ apps and contains 2,461 task templates. Each template is instantiated into eight task instances by sampling its parameters, and each instance is rolled out eight times with the teacher agent. We retain only successful trajectories that pass conversion-time validation, resulting in a corpus of 55,862 trajectories. We summarize the apps and task configurations accepted after validation in the supplementary material.

\section{Experiments}
\label{sec:experiments}

We evaluate whether DroidForge trajectories improve mobile GUI agents across backbones and benchmarks. We compare fine-tuned agents with their base models, i.e., the original backbones without fine-tuning, on AndroidWorld and the GUI-only track of MobileWorld. We also compare training-data sources and study the effect of history window size. In the result tables, \textbf{Base + DroidForge} denotes a backbone fine-tuned on \textbf{DroidCorpus}.

\subsection{Experimental Setup}

\medskip \noindent\textbf{Training and inference.}
We fine-tune Qwen3-VL~\cite{baiQwen3VLTechnicalReport2025} and Qwen3.5~\cite{qwen35} on successful DroidCorpus rollouts collected as described in Sec.~\ref{sec:trajectory_generation}, keeping the vision encoder and vision-language aligner frozen. Each training input contains the task instruction, the current
screenshot, and responses from up to 20 previous interaction steps.
Each response, including the training target, consists of a thought and a structured action call. Screenshots are processed at a resolution of $1080\times2400$ pixels, and the loss is computed only on target-response tokens. At inference time, the agent builds its history from its own previous responses. It performs visual grounding by directly predicting coordinates in the $[0,999]$ range, which are rescaled to screen pixels before execution. We summarize the training and decoding settings and provide a training example in the supplementary material.

\medskip \noindent\textbf{Benchmarks.}
We evaluate on two interactive benchmarks in which the agent operates a real Android emulator and task success is determined from the final device state. AndroidWorld~\cite{rawles2025androidworld} provides 116 tasks  across 20 applications. 

MobileWorld~\cite{kong2026mobileworld} is a newer and more challenging suite of 201 tasks across 20 applications. Its tasks are longer and more often span multiple applications: they average 27.8 steps versus 14.3 for AndroidWorld, and 62.2\% involve more than one application versus 9.5\%. We use its GUI-only subset, which contains 116 tasks. On both benchmarks, we report the task success \textbf{(SR)} rate.

\subsection{Main Results}

\noindent\textbf{Results on AndroidWorld:} \ 
Table~\ref{tab:androidworld} compares results obtained by models fine-tuned on DroidCorpus with their base models and previously published results for other GUI agents on AndroidWorld.  
Fine-tuning improves the SR of every backbone. For Qwen3-VL-2B, SR increases from 36.4\% to 75.9\%, an absolute gain of 39.5 percentage points. For Qwen3.5-4B, SR rises from 57.6\% to 86.2\%, a gain of 28.6 points, outperforming the reported scores of Qwen3.6-27B (70.3\%), Qwen3.8-27B (81.9\%), and Qwen3.8-Flash-Next (84.5\%). These results suggest that training on DroidCorpus can make a compact backbone competitive with substantially larger models. Among our fine-tuned models, Qwen3.5-9B achieves the highest SR at 87.1\%, exceeding all results in this comparison.

\begin{table}[t]
    \centering
    \caption{
    \textbf{AndroidWorld success rates by backbone.}
    For reference, Qwen reports success rates of 70.3\% for Qwen3.6-27B,
    81.9\% for Qwen3.8-27B~\cite{qwen38_27b},
    and 84.5\% for Qwen3.8-Flash-Next. "Base model" is the original backbone without fine-tuning.
}
    \label{tab:androidworld}
    \footnotesize
    \setlength{\tabcolsep}{3pt}
    \setlength{\aboverulesep}{1.5pt}
    \setlength{\belowrulesep}{1.5pt}
    \begin{tabular*}{\columnwidth}{@{}l@{\extracolsep{\fill}}lr@{}}
        \toprule
        Backbone & Model & SR (\%) $\uparrow$ \\
        \midrule
        Qwen3-VL-2B & Base model & 36.4 \\
        & MAI-UI~\cite{zhouMAIUITechnicalReport2025} & 49.1 \\
        & UI-Venus 1.5~\cite{veuns-teamUIVenus15TechnicalReport2026} & 55.6 \\
        & \textbf{Base + DroidForge} & \textbf{75.9} \\
        \midrule
        Qwen3-VL-4B & Base model & 45.3 \\
        & Step-GUI~\cite{yan2025stepguitechnicalreport} & 75.8 \\
        & UI-Voyager~\cite{linUIVoyagerSelfEvolvingGUI2026} & \textbf{81.0} \\
        & \textbf{Base + DroidForge} & \textbf{81.0} \\
        \midrule
        Qwen3-VL-8B & Base model & 47.6 \\
        & ForgeQwen3~\cite{liuMobileForgeAnnotationFreeAdaptation2026} & 67.2 \\
        & AnchorGUI~\cite{anchorgui} & 69.2 \\
        & MAI-UI~\cite{zhouMAIUITechnicalReport2025} & 70.7 \\
        & GHD~\cite{li2026screenshotknowsgatedhindsight} & 73.3 \\
        & UI-Venus 1.5~\cite{veuns-teamUIVenus15TechnicalReport2026} & 73.7 \\
        & OpenMobile~\cite{chengOpenMobileBuildingOpen2026} & 78.0 \\
        & GUI-SD-v2~\cite{zhang2026learnactinteractionsonpolicy} & 79.3 \\
        & Step-GUI~\cite{yan2025stepguitechnicalreport} & 80.2 \\
        & \textbf{Base + DroidForge} & \textbf{85.3} \\
        
        \midrule
        Qwen3.5-4B & Base model & 57.6 \\
        & UI-KOBE~\cite{chai2026ui} & 70.7 \\
        & PhoneBuddy~\cite{tang2026phonebuddy} & 83.2 \\
        & \textbf{Base + DroidForge} & \textbf{86.2} \\

        \midrule
        Qwen3.5-9B & Base model & 57.8 \\
        & UI-Venus-2~\cite{venusteam2026uivenus2technicalreport} & 80.2 \\
        & OpenMobile-2~\cite{yan2026openmobile2buildingversatilemobile} & 83.6 \\
        & \textbf{Base + DroidForge} & \textbf{87.1} \\

        % Qwen3.6-27B & UI-Venus-2~\cite{venusteam2026uivenus2technicalreport} & 84.0 \\
        % Qwen3.8-27B & Base model~\cite{qwen38_27b} & 81.9 \\
        % Qwen3.8 (125B-A6B)
        % & Flash-Next~\cite{qiu2026designqwen38nextarchitectureevaluation} & 84.5 \\
        
        \bottomrule
    \end{tabular*}
\end{table}

\begin{table}[t]
    \centering
    \caption{
        \textbf{MobileWorld GUI-only results by backbone.}
    }
    \label{tab:mobileworld}
    \footnotesize
    \setlength{\tabcolsep}{3pt}
    \setlength{\aboverulesep}{1.5pt}
    \setlength{\belowrulesep}{1.5pt}
    \begin{tabular*}{\columnwidth}{@{}l@{\extracolsep{\fill}}lr@{}}
        \toprule
        Backbone & Model & SR (\%) $\uparrow$ \\
        \midrule
        % Qwen3-VL-2B & Base model & -- \\
        % & MAI-UI~\cite{zhouMAIUITechnicalReport2025} & 11.1 \\
        % & \textbf{Base + DroidForge} & -- \\
        % \midrule
        % Qwen3-VL-4B & Base model & 6.8 \\
        % & Step-GUI~\cite{chengOpenMobileBuildingOpen2026} & 16.1 \\
        % & \textbf{Base + DroidForge} & -- \\
        % \midrule
        Qwen3-VL-8B & Base model & 9.4 \\
        % & ForgeQwen3~\cite{liuMobileForgeAnnotationFreeAdaptation2026} & 10.3 \\
        % & OpenMobile~\cite{chengOpenMobileBuildingOpen2026} & 24.8 \\
        & UI-Venus 1.5~\cite{veuns-teamUIVenus15TechnicalReport2026} & 22.2 \\
        & MAI-UI~\cite{zhouMAIUITechnicalReport2025} & 27.5 \\
        
        % & GUI-SD-v2~\cite{zhang2026learnactinteractionsonpolicy} & 31.6 \\
        % & ForgeOwl~\cite{liuMobileForgeAnnotationFreeAdaptation2026} & 41.0 \\
        % & \textbf{Base + DroidForge} & -- \\
        % \midrule
        % Qwen3.5-9B & Base model & 18.0 \\
        % % & Trace2World~\cite{trace2world2026} & 27.4 \\
        % & OpenMobile-2 (RL)~\cite{yan2026openmobile2buildingversatilemobile} & 38.5 \\
        % & UI-Venus-2~\cite{venusteam2026uivenus2technicalreport} & 65.8 \\
        & \textbf{Base + DroidForge} &\textbf{ 38.5} \\
        \midrule
        Qwen3.5-4B & Base model & 12.8\\
        % Qwen3.8-27B & Base model & 32.5 \\
        
        & \textbf{Base + DroidForge} & \textbf{38.8} \\

        \midrule
        Qwen3.5-9B & Base model & 18.0 \\
        & OpenMobile-2~\cite{yan2026openmobile2buildingversatilemobile} & 38.5 \\
        & UI-Venus-2~\cite{venusteam2026uivenus2technicalreport} & \textbf{65.8} \\
        & \textbf{Base + DroidForge} & 44.8 \\
        \bottomrule
    \end{tabular*}
\end{table}

\medskip \noindent\textbf{Results on MobileWorld:}
\label{sec:mobileworld-results}
We next evaluate whether training on DroidCorpus transfers to MobileWorld. As shown in Table~\ref{tab:mobileworld}, fine-tuning improves the SR of all three backbones. For example, Qwen3.5-9B improves from 18.0\% to 44.8\%, an absolute gain of 26.8 percentage points. 
 
The fine-tuned Qwen3.5-4B reaches 38.8\%, similar to that of the fine-tuned Qwen3-VL-8B (38.5\%). This suggests that high-quality interaction data can make smaller models competitive with larger ones. 
Although DroidCorpus substantially improves MobileWorld performance, our models still trail UI-Venus-2. Two factors may contribute to this gap. First, DroidCorpus consists of only English tasks, whereas MobileWorld includes approximately 12 Chinese-language tasks. Second, UI-Venus-2 includes a grounding-focused pretraining stage~\cite{venusteam2026uivenus2technicalreport}, which may benefit text-intensive interactions that require OCR and document understanding. Although we do not establish a causal relationship, these differences suggest two complementary directions for improvement: multilingual task generation and additional training on grounding and text-rich interfaces.

\medskip 
\noindent\textbf{Effect of Training-Data Source:} 
We next study the effect of training-data source and composition (Table~\ref{tab:data-source}). Fine-tuning on the full DroidCorpus improves the base model Qwen3.5-4B's success rate by 28.6 percentage points on AndroidWorld and 26.0 points on MobileWorld (Tables~\ref{tab:androidworld} and~\ref{tab:mobileworld}). To assess whether these gains transfer beyond the training apps, we fine-tune on only the OOD subset, which covers 90 F-Droid apps and excludes all applications from both benchmarks. This variant retains most of the gains, improving success rates by 22.6 and 21.6 points, respectively. Using the full corpus provides a further 6.0 and 4.4 points.

\begin{table}[t]
    \centering
    \caption{
    \textbf{Effect of training-data source and composition.}
       All variants fine-tune Qwen3.5-4B with the same optimization budget and inference configuration.
    SR denotes success rate ; AW and MW denote AndroidWorld and MobileWorld, respectively.
    OOD indicates that no training application appears in either AW or MW.
    %The OOD subset excludes 5 F-Droid apps with no successful rollouts.
    % \todo{\#apps to be consistent with 19 AW, 7 MW, 95 F-Droid. Remove colummns Apps and Tasks. }
    }
    \label{tab:data-source}
    \small
    \setlength{\tabcolsep}{4pt}
    \renewcommand{\arraystretch}{1.12}
    \begin{tabular*}{\columnwidth}{@{\extracolsep{\fill}}lrcc@{}}
        \toprule
        Training data & Apps & AW SR & MW SR \\
        \midrule
        %None (Base model)   & 0   & 57.6 & 12.8 \\ Already shown in Table 1.
        % AndroidWorld      & 20 & 116 & 91.3 & 19.8 \\
        % \midrule
        % \multicolumn{5}{@{}l}{\textit{DroidForge}} \\
        \quad F-Droid 90 apps (OOD) & 90  & 80.2 & 34.4   \\
        \quad Full DroidCorpus      & 116 & 86.2 & 38.8 \\
 %       \quad + Pretraining & --  & --    & --   & --   \\
        \bottomrule
    \end{tabular*}
\end{table}

\medskip 
\noindent\textbf{Effect of Action History:} 
The same interface can appear at different stages of a task, so the current screenshot alone may not reveal the agent's progress. A textual interaction history can help the agent track previous attempts and determine what remains to be done~\cite{liu2026memoryguiagentsreally}. On AndroidWorld, we vary the number of previous steps included in the text history, each represented by its thought and action. As shown in Table~\ref{tab:action-history}, the Qwen3.5-4B-based agent achieves a 52.6\% success rate without history. Including 10 previous steps raises this to 79.3\%, and 20 steps yields the best result at 86.2\%. Extending the history to 30 steps provides no further improvement (85.3\%). These results highlight the importance of interaction history, with 20 steps performing best among the evaluated settings.

\medskip 
\noindent\textbf{Overall Finding:} DroidCorpus consistently improves GUI-agent performance on AndroidWorld and MobileWorld, with substantial gains transferring to unseen applications, while the history-window study highlights the importance of retaining sufficient interaction context.

\begin{table}[t]
    \centering
    \caption{\textbf{Effect of action history on AndroidWorld when fine-tuning Qwen3.5-4B.} The window
    caps the number of most recent steps whose thought and action are included as text at each step.}
    \label{tab:action-history}
    \footnotesize
    \begin{tabular*}{\columnwidth}{@{}l@{\extracolsep{\fill}}cccc@{}}
        \toprule
        History length (steps) & 0 & 10 & 20 & 30 \\
        \midrule
        Success (\%) $\uparrow$ & 52.6 & 79.3 & \textbf{86.2} & 85.3 \\
        \bottomrule
    \end{tabular*}
\end{table}

\section{Conclusion}
We presented \textbf{DroidForge}, an agentic framework that uses Android application source code and LLM-based agents to automate task construction and trajectory collection. DroidForge generates parameterized task templates, executable state-construction code, and programmatic completion checks, then validates and refines them through execution in Android emulators. We demonstrate its scalability by generating over 2,400 tasks and show that the resulting \textbf{DroidCorpus} substantially improves GUI-agent performance across backbones with up to 9B parameters. Constructing coherent multi-app tasks remains challenging. Future work will extend DroidForge to more complex and realistic workflows. %, including tasks that require interaction with human users, as well as complementary grounding to improve on-screen text understanding.

%\clearpage

\section*{LLM Usage Statement} 
In our work, Codex, powered by GPT 5.6 Luna, was used extensively to generate code for constructing the initial and golden states of synthetic tasks and for evaluating task completion through score functions. The agent's web search functionality was disabled throughout this implementation process. Conversational LLMs were also used to improve the grammar and clarity of the manuscript. The research ideas and initial drafts were developed by the authors.

{
    \small
    \bibliographystyle{ieeenat_fullname}
    \bibliography{main}

\begin{thebibliography}{45}
\providecommand{\natexlab}[1]{#1}
\providecommand{\url}[1]{\texttt{#1}}
\expandafter\ifx\csname urlstyle\endcsname\relax
  \providecommand{\doi}[1]{doi: #1}\else
  \providecommand{\doi}{doi: \begingroup \urlstyle{rm}\Url}\fi

\bibitem[Bai et~al.(2025)Bai, Cai, Chen, Chen, Chen, Cheng, Deng, Ding, Gao, Ge, Ge, Guo, Huang, Huang, Huang, Hui, Jiang, Li, Li, Li, Li, Lin, Lin, Liu, Liu, Liu, Liu, Liu, Liu, Lu, Luo, Lv, Men, Meng, Ren, Ren, Song, Sun, Tang, Tu, Wan, Wang, Wang, Wang, Wang, Xie, Xu, Xu, Xu, Yang, Yang, Yang, Yang, Yu, Zhang, Zhang, Zhang, Zheng, Zhong, Zhou, Zhou, Zhou, Zhu, and Zhu]{baiQwen3VLTechnicalReport2025}
Shuai Bai, Yuxuan Cai, Ruizhe Chen, Keqin Chen, Xionghui Chen, Zesen Cheng, Lianghao Deng, Wei Ding, Chang Gao, Chunjiang Ge, Wenbin Ge, Zhifang Guo, Qidong Huang, Jie Huang, Fei Huang, Binyuan Hui, Shutong Jiang, Zhaohai Li, Mingsheng Li, Mei Li, Kaixin Li, Zicheng Lin, Junyang Lin, Xuejing Liu, Jiawei Liu, Chenglong Liu, Yang Liu, Dayiheng Liu, Shixuan Liu, Dunjie Lu, Ruilin Luo, Chenxu Lv, Rui Men, Lingchen Meng, Xuancheng Ren, Xingzhang Ren, Sibo Song, Yuchong Sun, Jun Tang, Jianhong Tu, Jianqiang Wan, Peng Wang, Pengfei Wang, Qiuyue Wang, Yuxuan Wang, Tianbao Xie, Yiheng Xu, Haiyang Xu, Jin Xu, Zhibo Yang, Mingkun Yang, Jianxin Yang, An Yang, Bowen Yu, Fei Zhang, Hang Zhang, Xi Zhang, Bo Zheng, Humen Zhong, Jingren Zhou, Fan Zhou, Jing Zhou, Yuanzhi Zhu, and Ke Zhu.
\newblock Qwen3-{{VL Technical Report}}.
\newblock \emph{arXiv preprint}, arXiv:2511.21631, 2025.

\bibitem[Cao et~al.(2026{\natexlab{a}})Cao, Duan, Fu, Gao, Lian, Liu, Liu, Qu, Wu, Yu, Chen, Cui, Du, Jia, Li, Liu, Liu, Lu, Luo, Sun, Sun, Tan, Wang, Wu, Xiong, Yang, Yuan, Zhang, Zhang, Zhu, Luan, and Zou]{cao2026xiaomigui0technicalreport}
Wanxia Cao, Chengzhen Duan, Pei Fu, Pengzhi Gao, Niu Lian, Fazhan Liu, Hui Liu, Heng Qu, Qinzhuo Wu, Zhehao Yu, Tongbo Chen, Shiqi Cui, Anan Du, Shukai Jia, Yuanfa Li, Wei Liu, Yike Liu, Wenchao Lu, Zhenbo Luo, Haoyuan Sun, Jiatong Sun, Cheng Tan, Yajie Wang, Changqiao Wu, Tao Xiong, Jiahui Yang, Yuxuan Yuan, Ruoceng Zhang, Shaojie Zhang, Jian Zhu, Jian Luan, and Cong Zou.
\newblock Xiaomi-gui-0 technical report.
\newblock \emph{arXiv preprint}, arXiv:2606.31410, 2026{\natexlab{a}}.

\bibitem[Cao et~al.(2026{\natexlab{b}})Cao, Ran, Wu, Guo, Chen, Li, Cao, Zhi, Yu, Li, Yang, and Xie]{cao2026guigenesisautomatedsynthesisefficient}
Yuan Cao, Dezhi Ran, Mengzhou Wu, Yuzhe Guo, Xin Chen, Ang Li, Gang Cao, Gong Zhi, Hao Yu, Linyi Li, Wei Yang, and Tao Xie.
\newblock Gui-genesis: Automated synthesis of efficient environments with verifiable rewards for gui agent post-training.
\newblock \emph{arXiv preprint}, arXiv:2602.14093, 2026{\natexlab{b}}.

\bibitem[Chai et~al.(2026)Chai, Xiao, Fu, Chen, Liu, and Li]{chai2026ui}
Yuxiang Chai, Han Xiao, Xinyu Fu, Jinpeng Chen, Rui Liu, and Hongsheng Li.
\newblock Ui-kobe: Knowledge-oriented behavior exploration for lightweight graph-guided gui agents.
\newblock \emph{arXiv preprint arXiv:2605.29534}, 2026.

\bibitem[Chen et~al.(2026)Chen, Zhou, cai, Zhang, Tong, Zhang, Kong, Liu, Liu, Wang, Wang, Jin, and HOI]{chenUIInsEnhancingGUI2025}
Liangyu Chen, Hanzhang Zhou, chenglin cai, Jianan Zhang, Panrong Tong, Xu Zhang, Quyu Kong, Chen Liu, Yuqi Liu, Wenxuan Wang, Yue Wang, Qin Jin, and Steven HOI.
\newblock Ui-ins: Enhancing gui grounding with multi-perspective instruction as reasoning.
\newblock In \emph{International Conference on Learning Representations}, pages 54418--54444, 2026.

\bibitem[Cheng et~al.(2026)Cheng, Li, Ma, Chen, Cao, Sun, Ding, Xu, Yan, Chen, Luu, Zhang, Lu, and Lin]{chengOpenMobileBuildingOpen2026}
Kanzhi Cheng, Zehao Li, Zheng Ma, Nuo Chen, Jialin Cao, Qiushi Sun, Zichen Ding, Fangzhi Xu, Hang Yan, Jiajun Chen, Anh~Tuan Luu, Jianbing Zhang, Lewei Lu, and Dahua Lin.
\newblock {{OpenMobile}}: {{Building Open Mobile Agents}} with {{Task}} and {{Trajectory Synthesis}}.
\newblock \emph{arXiv preprint}, arXiv:2604.15093, 2026.

\bibitem[Gandhi et~al.(2026)Gandhi, Garg, Goodman, and Papailiopoulos]{gandhi2026endlessterminalsscalingrl}
Kanishk Gandhi, Shivam Garg, Noah~D. Goodman, and Dimitris Papailiopoulos.
\newblock Endless terminals: Scaling rl environments for terminal agents.
\newblock \emph{arXiv preprint}, arXiv:2601.16443, 2026.

\bibitem[GELab-Team and StepFun(2025)]{yan2025stepguitechnicalreport}
GELab-Team and StepFun.
\newblock Step-gui technical report.
\newblock \emph{ArXiv}, abs/2512.15431, 2025.

\bibitem[Gu et~al.(2026)Gu, Jiang, Chi, Liu, Wang, Yu, Berseth, and Wang]{guGeneralizationOnlineReinforcement2026}
Li Gu, Zihuan Jiang, Zhixiang Chi, Huan Liu, Ziqiang Wang, Yuanhao Yu, Glen Berseth, and Yang Wang.
\newblock Generalization in {{Online Reinforcement Learning}} for {{Mobile Agents}}.
\newblock \emph{arXiv preprint}, arXiv:2603.07432, 2026.

\bibitem[Jain et~al.(2025)Jain, Singh, Shetty, Zhang, Zheng, Sen, and Stoica]{jain2025regym}
Naman Jain, Jaskirat Singh, Manish Shetty, Tianjun Zhang, Liang Zheng, Koushik Sen, and Ion Stoica.
\newblock R2e-gym: Procedural environment generation and hybrid verifiers for scaling open-weights {SWE} agents.
\newblock In \emph{Second Conference on Language Modeling}, 2025.

\bibitem[Jin et~al.(2026)Jin, Sun, Xu, Ma, and Lu]{anchorgui}
Shengjie Jin, Zelong Sun, Hengbo Xu, Yanbiao Ma, and Zhiwu Lu.
\newblock \emph{AnchorGUI: Asymmetric Memory for Dual-Scale Learning in GUI Navigation}, page 97–113.
\newblock Springer Nature Switzerland, 2026.

\bibitem[Kong et~al.(2026)Kong, Zhang, Yang, Gao, Liu, Tong, Cai, Zhou, Zhang, Chen, Liu, Hoi, and Wang]{kong2026mobileworld}
Quyu Kong, Xu Zhang, Zhenyu Yang, Nolan Gao, Chen Liu, Panrong Tong, Chenglin Cai, Hanzhang Zhou, Jianan Zhang, Liangyu Chen, Zhidan Liu, Steven Hoi, and Yue Wang.
\newblock {M}obile{W}orld: Benchmarking autonomous mobile agents in agent-user interactive and {MCP}-augmented environments.
\newblock In \emph{Proceedings of the 64th Annual Meeting of the {A}ssociation for {C}omputational {L}inguistics (Volume 1: Long Papers)}, pages 6142--6167, San Diego, California, United States, 2026. Association for Computational Linguistics.

\bibitem[Li et~al.(2026)Li, Liu, Chu, Yu, and Li]{li2026screenshotknowsgatedhindsight}
Weiwei Li, Junzhuo Liu, Tong Chu, Hengfu Yu, and Wen Li.
\newblock The next screenshot knows: Gated hindsight distillation for mobile gui agents.
\newblock \emph{arXiv preprint}, arXiv:2608.06065, 2026.

\bibitem[Lin et~al.(2026)Lin, Liu, Yang, Lyu, Gao, Liu, Lu, Yu, Yang, Li, Ye, and Jiang]{linUIVoyagerSelfEvolvingGUI2026}
Zichuan Lin, Feiyu Liu, Yijun Yang, Jiafei Lyu, Yiming Gao, Yicheng Liu, Zhicong Lu, Yangbin Yu, Mingyu Yang, Junyou Li, Deheng Ye, and Jie Jiang.
\newblock {{UI-Voyager}}: {{A Self-Evolving GUI Agent Learning}} via {{Failed Experience}}.
\newblock \emph{arXiv preprint}, arXiv:2603.24533, 2026.

\bibitem[Liu et~al.(2026{\natexlab{a}})Liu, Chen, Zhou, Zhang, Kong, Tong, Wang, Yu, Hoi, and Wang]{liu2026memoryguiagentsreally}
Chen Liu, Ling Chen, Hanzhang Zhou, Xu Zhang, Quyu Kong, Panrong Tong, Wenhao Wang, Xin Yu, Steven Hoi, and Yue Wang.
\newblock What memory do gui agents really need? from passive records to active task-driving states.
\newblock \emph{arXiv preprint}, arXiv:2606.31612, 2026{\natexlab{a}}.

\bibitem[Liu et~al.(2026{\natexlab{b}})Liu, Zhao, Wu, Yin, Li, Liu, Liu, Qi, Wang, Guo, Zhang, and Liu]{liuMobileForgeAnnotationFreeAdaptation2026}
Guangyi Liu, Pengxiang Zhao, Gao Wu, Yiwen Yin, Mading Li, Liang Liu, Congxiao Liu, Zhang Qi, Mengyan Wang, Liang Guo, Jiangning Zhang, and Yong Liu.
\newblock {MobileForge: Annotation-Free Adaptation for Mobile GUI Agents with Hierarchical Feedback-Guided Policy Optimization}.
\newblock \emph{arXiv preprint}, arXiv:2606.19930, 2026{\natexlab{b}}.

\bibitem[Liu et~al.(2026{\natexlab{c}})Liu, Lai, Li, Lyu, Jason, Guo, Fang, Ding, Zhang, Wang, Shen, Zhou, Wu, Tang, Fan, Peng, Ruan, Zhang, Zhang, Hu, Wang, Wen, Yan, and Tang]{tang2026phoneworld}
Yuxuan Liu, Xin Lai, Junyi Li, Pengyuan Lyu, Jason, Yiduo Guo, Zhengyao Fang, Yang Ding, Yi Zhang, Weinong Wang, Huawen Shen, Xingran Zhou, Liang Wu, Fei Tang, Sunqi Fan, Shangpin Peng, Zheng Ruan, Anran Zhang, Chengquan Zhang, Han Hu, Benyou Wang, Ji-Rong Wen, Rui Yan, and Zhengyang Tang.
\newblock {PhoneWorld: From Real-App Trajectories to Dynamic and Verifiable Environments for Phone-Use Agents}.
\newblock \emph{arXiv preprint arXiv:2605.29486}, 2026{\natexlab{c}}.

\bibitem[Nguyen et~al.(2025)Nguyen, Chen, Wang, Wu, Park, Hu, Lyu, Wu, Aponte, Xia, Li, Shi, Chen, Lai, Xie, Kim, Zhang, Yu, Tanjim, Ahmed, Mathur, Yoon, Yao, Kveton, Kil, Nguyen, Bui, Zhou, Rossi, and Dernoncourt]{nguyenGUIAgentsSurvey2025}
Dang Nguyen, Jian Chen, Yu Wang, Gang Wu, Namyong Park, Zhengmian Hu, Hanjia Lyu, Junda Wu, Ryan Aponte, Yu Xia, Xintong Li, Jing Shi, Hongjie Chen, Viet~Dac Lai, Zhouhang Xie, Sungchul Kim, Ruiyi Zhang, Tong Yu, Mehrab Tanjim, Nesreen~K. Ahmed, Puneet Mathur, Seunghyun Yoon, Lina Yao, Branislav Kveton, Jihyung Kil, Thien~Huu Nguyen, Trung Bui, Tianyi Zhou, Ryan~A. Rossi, and Franck Dernoncourt.
\newblock {GUI} agents: A survey.
\newblock In \emph{Findings of the {A}ssociation for {C}omputational {L}inguistics: {ACL} 2025}, pages 22522--22538, Vienna, Austria, 2025. Association for Computational Linguistics.

\bibitem[Qin et~al.(2025)Qin, Ye, Fang, Wang, Liang, Tian, Zhang, Li, Li, Huang, Zhong, Li, Yang, Miao, Lin, Liu, Jiang, Ma, Li, Xiao, Cai, Li, Zheng, Jin, Li, Zhou, Wang, Chen, Li, Yang, Liu, Lin, Peng, Liu, and Shi]{qin2025uitarspioneeringautomatedgui}
Yujia Qin, Yining Ye, Jun-Jie Fang, Hao-Ming Wang, Shi-Hao Liang, Shi-Zuo Tian, Jun-Da Zhang, Jia-Hao Li, Yunxin Li, Shijue Huang, Wan-Jun Zhong, Kuanye Li, Jiale Yang, Yu Miao, Wo-Yu Lin, Long-Xiang Liu, Xu Jiang, Qian-Li Ma, Jing-Yu Li, Xiaojun Xiao, Kai-Tong Cai, Chuang Li, Yao-Wei Zheng, Chaolin Jin, Chen Li, Xiao Zhou, Minchao Wang, Hao-Lin Chen, Zhao-Jian Li, Hai-Hua Yang, Haifeng Liu, Feng Lin, Tao Peng, Xin Liu, and Guang Shi.
\newblock Ui-tars: Pioneering automated gui interaction with native agents.
\newblock \emph{ArXiv}, abs/2501.12326, 2025.

\bibitem[Qiu et~al.(2026)Qiu, Wang, Li, Li, Xu, Wang, Zhang, Men, Mao, Zhang, Zhou, Luo, Huang, Lian, Huang, Chen, Zhang, Xu, Wang, Chen, Wang, Jiang, Yuan, Sun, Jin, Zhang, Wang, Ren, Wang, Zhang, Dong, Cao, Ma, Mao, Zheng, and Liu]{qiu2026designqwen38nextarchitectureevaluation}
Zihan Qiu, Zekun Wang, Xiao Li, Yanpeng Li, Yang Xu, Yixuan Wang, Huaqing Zhang, Rui Men, Bochao Mao, Chengruidong Zhang, Fan Zhou, Hao Luo, Haofeng Huang, Haoran Lian, Haoyan Huang, Hongqing Chen, Jianwei Zhang, Jing Xu, Junjie Wang, Langshi Chen, Liangyu Wang, Linlang Jiang, Man Yuan, Minmin Sun, Peng Jin, Siqi Zhang, Siyu Wang, Xingzhang Ren, Yakai Wang, Yi Zhang, Yiming Dong, Yizhong Cao, Yubo Ma, Yunfei Mao, Bo Zheng, and Dayiheng Liu.
\newblock On the design of qwen3.8-next architecture: Evaluation, efficiency, and training stability.
\newblock \emph{arXiv preprint}, arXiv:2608.30320, 2026.

\bibitem[{Qwen Team}(2026{\natexlab{a}})]{qwen35}
{Qwen Team}.
\newblock {Qwen3.5}: Towards native multimodal agents.
\newblock \url{https://qwen.ai/blog?id=qwen3.5}, 2026{\natexlab{a}}.

\bibitem[{Qwen Team}(2026{\natexlab{b}})]{qwen38_27b}
{Qwen Team}.
\newblock {Qwen3.8-27B}.
\newblock \url{https://huggingface.co/Qwen/Qwen3.8-27B}, 2026{\natexlab{b}}.
\newblock Hugging Face model card.

\bibitem[Ramrakhya et~al.(2025)Ramrakhya, Szot, Attia, Yang, Nguyen, Mazoure, Gan, Agrawal, and Toshev]{ramrakhya2025scalingsynthetictaskgeneration}
Ram Ramrakhya, Andrew Szot, Omar Attia, Yuhao Yang, Anh Nguyen, Bogdan Mazoure, Zhe Gan, Harsh Agrawal, and Alexander Toshev.
\newblock Scaling synthetic task generation for agents via exploration.
\newblock \emph{arXiv preprint}, arXiv:2509.25047, 2025.

\bibitem[Rawles et~al.(2025)Rawles, Clinckemaillie, Chang, Waltz, Lau, Fair, Li, Bishop, Li, Campbell-Ajala, Toyama, Berry, Tyamagundlu, Lillicrap, and Riva]{rawles2025androidworld}
Christopher Rawles, Sarah Clinckemaillie, Yifan Chang, Jonathan Waltz, Gabrielle Lau, Marybeth Fair, Alice Li, William~E Bishop, Wei Li, Folawiyo Campbell-Ajala, Daniel~Kenji Toyama, Robert~James Berry, Divya Tyamagundlu, Timothy~P Lillicrap, and Oriana Riva.
\newblock {AndroidWorld: A Dynamic Benchmarking Environment for Autonomous Agents}.
\newblock In \emph{The Thirteenth International Conference on Learning Representations}, 2025.

\bibitem[Seed(2025)]{wangUITARS2TechnicalReport2025}
ByteDance Seed.
\newblock {UI-TARS-2 Technical Report: Advancing GUI Agent with Multi-Turn Reinforcement Learning}.
\newblock \emph{arXiv preprint}, arXiv:2509.02544, 2025.

\bibitem[Shao et~al.(2026)Shao, Gao, Xie, Li, Zhou, Wang, Guan, and Chen]{shao2026hats}
Rui Shao, Ruize Gao, Bin Xie, Yixing Li, Kaiwen Zhou, Shuai Wang, Weili Guan, and Gongwei Chen.
\newblock Hats: Hardness-aware trajectory synthesis for gui agents.
\newblock In \emph{Proceedings of the IEEE/CVF Conference on Computer Vision and Pattern Recognition (CVPR)}, 2026.

\bibitem[Shao et~al.(2024)Shao, Wang, Zhu, Xu, Song, Bi, Zhang, Zhang, Li, Wu, and Guo]{shao2024deepseekmathpushinglimitsmathematical}
Zhihong Shao, Peiyi Wang, Qihao Zhu, Runxin Xu, Junxiao Song, Xiao Bi, Haowei Zhang, Mingchuan Zhang, Y.~K. Li, Y. Wu, and Daya Guo.
\newblock Deepseekmath: Pushing the limits of mathematical reasoning in open language models.
\newblock \emph{arXiv preprint}, arXiv:2402.03300, 2024.

\bibitem[Tang et~al.(2026{\natexlab{a}})Tang, Gu, Lu, Zhang, Zeng, Shen, Meng, Yan, Zhang, Shen, Lu, and Zhuang]{tang2026gui}
Fei Tang, Zhangxuan Gu, Zhengxi Lu, Shangzhan Zhang, Zhengwen Zeng, Shuheng Shen, Changhua Meng, Yuchen Yan, Wenqi Zhang, Yongliang Shen, Weiming Lu, and Yueting Zhuang.
\newblock Gui-sage: Enhancing gui automation with self-explanatory learning.
\newblock In \emph{Proceedings of the IEEE/CVF Conference on Computer Vision and Pattern Recognition (CVPR)}, pages 13007--13016, 2026{\natexlab{a}}.

\bibitem[Tang et~al.(2026{\natexlab{b}})Tang, Lai, Lyu, Wang, Bai, Li, Guo, Shen, Liu, Li, Fang, Ding, Zhang, Wang, Zhou, Wu, Tang, Fan, Peng, Ruan, Zhang, Wang, Wen, Yan, Zhang, and Hu]{tang2026phonebuddy}
Zhengyang Tang, Xin Lai, Pengyuan Lyu, Xinyuan Wang, Tianyi Bai, Chenxin Li, Yiduo Guo, Huawen Shen, Yuxuan Liu, Junyi Li, Zhengyao Fang, Yang Ding, Yi Zhang, Weinong Wang, Xingran Zhou, Liang Wu, Fei Tang, Sunqi Fan, Shangpin Peng, Zheng Ruan, Anran Zhang, Benyou Wang, Ji-Rong Wen, Rui Yan, Chengquan Zhang, and Han Hu.
\newblock {PhoneBuddy}: Training open models for agentic phone use.
\newblock \emph{arXiv preprint arXiv:2606.23049}, 2026{\natexlab{b}}.

\bibitem[Team et~al.(2026{\natexlab{a}})Team, Cai, Chen, Chen, Chen, Gao, Gu, Guo, Hu, Jiang, Li, Li, Lin, Ma, Meng, Peng, Qiu, Shen, Shui, Wang, Wen, Xu, Yan, Yang, Yao, Yu, Zeng, Zhang, Zhang, Zhao, and Zhou]{venusteam2026uivenus2technicalreport}
Venus Team, Zhuohan Cai, Haoxing Chen, Jiaxuan Chen, Weizhi Chen, Changlong Gao, Zhangxuan Gu, Yuan Guo, Yusong Hu, Jianrong Jiang, Jianguo Li, Runze Li, Jinzhen Lin, Zhenyu Ma, Changhua Meng, Han Peng, Xinyu Qiu, Shuheng Shen, Zhongyi Shui, Weiqiang Wang, Ming Wen, Zhuoer Xu, Hang Yan, Kaiwen Yang, Ruilin Yao, Nanjun Yu, Zhengwen Zeng, Lianrui Zhang, Yunzhu Zhang, Zhe Zhao, and Beitong Zhou.
\newblock Ui-venus-2 technical report.
\newblock \emph{arXiv preprint}, arXiv:2609.00028, 2026{\natexlab{a}}.

\bibitem[Team et~al.(2026{\natexlab{b}})Team, Gao, Gu, Liu, Qiu, Shen, Wen, Xia, Xu, Zeng, Zhou, Zhou, Chen, Dai, Dou, Gong, Guo, Guo, Li, Li, Lin, Zhou, Zhu, Chen, Guo, Meng, and Wang]{veuns-teamUIVenus15TechnicalReport2026}
Venus Team, Changlong Gao, Zhangxuan Gu, Yulin Liu, Xinyu Qiu, Shuheng Shen, Yue Wen, Tianyu Xia, Zhenyu Xu, Zhengwen Zeng, Beitong Zhou, Xingran Zhou, Weizhi Chen, Sunhao Dai, Jingya Dou, Yichen Gong, Yuan Guo, Zhenlin Guo, Feng Li, Qian Li, Jinzhen Lin, Yuqi Zhou, Linchao Zhu, Liang Chen, Zhenyu Guo, Changhua Meng, and Weiqiang Wang.
\newblock {UI-Venus-1.5 Technical Report}.
\newblock \emph{arXiv preprint}, arXiv:2602.09082, 2026{\natexlab{b}}.

\bibitem[Wang et~al.(2026{\natexlab{a}})Wang, Lee, Lee, Lin, Dai, Chen, Chen, Yang, Liu, Shoeybi, Catanzaro, and Ping]{wang2026nemotroncascadescalingcascadedreinforcement}
Boxin Wang, Chankyu Lee, Nayeon Lee, Sheng-Chieh Lin, Wenliang Dai, Yang Chen, Yangyi Chen, Zhuolin Yang, Zihan Liu, Mohammad Shoeybi, Bryan Catanzaro, and Wei Ping.
\newblock Nemotron-cascade: Scaling cascaded reinforcement learning for general-purpose reasoning models.
\newblock \emph{arXiv preprint}, arXiv:2512.13607, 2026{\natexlab{a}}.

\bibitem[Wang et~al.(2026{\natexlab{b}})Wang, Lu, Wang, Bai, Liu, Zhang, Wang, Hu, Xie, Bai, Liu, Shen, Lin, and Yu]{wang2026cuagymscalingverifiabletraining}
Bowen Wang, Dunjie Lu, Junli Wang, Tianyi Bai, Shixuan Liu, Zhipeng Zhang, Haiquan Wang, Hao Hu, Tianbao Xie, Shuai Bai, Dayiheng Liu, Que Shen, Junyang Lin, and Tao Yu.
\newblock Cua-gym: Scaling verifiable training environments and tasks for computer-use agents.
\newblock \emph{arXiv preprint}, arXiv:2605.25624, 2026{\natexlab{b}}.

\bibitem[Wang et~al.(2025)Wang, Gao, Gu, Pu, Cui, Wei, Liu, Jing, Ye, Shao, Wang, Chen, Zhang, Yang, Wang, Wei, Yin, Li, Cui, Chen, Ding, Tian, Wu, Xie, Li, Yang, Duan, Wang, Hou, Hao, Zhang, Li, Zhao, Duan, Deng, Fu, He, Wang, He, Shi, He, Xiong, Lv, Wu, Shao, Zhang, Deng, Qi, Ge, Guo, Zhang, Zhang, Cao, Lin, Tang, Gao, Huang, Gu, Lyu, Tang, Wang, Lv, Ouyang, Wang, Dou, Zhu, Lu, Lin, Dai, Su, Zhou, Chen, Qiao, Wang, and Luo]{wang2025internvl35advancingopensourcemultimodal}
Weiyun Wang, Zhangwei Gao, Lixin Gu, Hengjun Pu, Long Cui, Xingguang Wei, Zhaoyang Liu, Linglin Jing, Shenglong Ye, Jie Shao, Zhaokai Wang, Zhe Chen, Hongjie Zhang, Ganlin Yang, Haomin Wang, Qi Wei, Jinhui Yin, Wenhao Li, Erfei Cui, Guanzhou Chen, Zichen Ding, Changyao Tian, Zhenyu Wu, Jingjing Xie, Zehao Li, Bowen Yang, Yuchen Duan, Xuehui Wang, Zhi Hou, Haoran Hao, Tianyi Zhang, Songze Li, Xiangyu Zhao, Haodong Duan, Nianchen Deng, Bin Fu, Yinan He, Yi Wang, Conghui He, Botian Shi, Junjun He, Yingtong Xiong, Han Lv, Lijun Wu, Wenqi Shao, Kaipeng Zhang, Huipeng Deng, Biqing Qi, Jiaye Ge, Qipeng Guo, Wenwei Zhang, Songyang Zhang, Maosong Cao, Junyao Lin, Kexian Tang, Jianfei Gao, Haian Huang, Yuzhe Gu, Chengqi Lyu, Huanze Tang, Rui Wang, Haijun Lv, Wanli Ouyang, Limin Wang, Min Dou, Xizhou Zhu, Tong Lu, Dahua Lin, Jifeng Dai, Weijie Su, Bowen Zhou, Kai Chen, Yu Qiao, Wenhai Wang, and Gen Luo.
\newblock Internvl3.5: Advancing open-source multimodal models in versatility, reasoning, and efficiency.
\newblock \emph{arXiv preprint}, arXiv:2508.18265, 2025.

\bibitem[Wang et~al.(2026{\natexlab{c}})Wang, Dai, Qiao, Wang, Chen, Cao, Qin, Wang, Zhang, Liu, Gu, Xu, and Zhi]{wang-etal-2026-gui0}
Xinyi Wang, Wei Dai, Kyle Qiao, Ke Wang, Peng Chen, Gang Cao, Kang Qin, Zhongpu Wang, Xiaode Zhang, Yanming Liu, Jihao Gu, Jingtao Xu, and Gong Zhi.
\newblock {GUI}0: Self-evolving foundational {GUI} agents in super app ecosystems.
\newblock In \emph{Proceedings of the 64th Annual Meeting of the {A}ssociation for {C}omputational {L}inguistics (Volume 1: Long Papers)}, pages 44348--44361, San Diego, California, United States, 2026{\natexlab{c}}. Association for Computational Linguistics.

\bibitem[Wang et~al.(2026{\natexlab{d}})Wang, Zhou, Tong, Kong, Li, Hoi, Qian, and Wang]{wang2026trace2world}
Zezhou Wang, Hanzhang Zhou, Panrong Tong, Quyu Kong, Pengxiang Li, Steven Hoi, Zhuzhong Qian, and Yue Wang.
\newblock Trace2world: Reconstructing app worlds from real interaction traces for scalable gui agent training.
\newblock \emph{arXiv preprint}, arXiv:2610.30792, 2026{\natexlab{d}}.

\bibitem[Wu et~al.(2026)Wu, Mo, Lu, Xing, Liu, Jing, Li, Shao, Hao, and Shi]{wu2026k2agentcoevolvingknowwhatknowhow}
Zhe Wu, Donglin Mo, Hongjin Lu, Junliang Xing, Jianheng Liu, Yuheng Jing, Kai Li, Kun Shao, Jianye Hao, and Yuanchun Shi.
\newblock $k^2$-agent: Co-evolving know-what and know-how for hierarchical mobile device control.
\newblock \emph{arXiv preprint}, arXiv:2603.00676, 2026.

\bibitem[Xu et~al.(2025)Xu, Liu, Liu, Fu, Zhang, Jing, Zhang, Wang, Zhao, and Dong]{xuMobileRLOnlineAgentic2025}
Yifan Xu, Xiao Liu, Xinghan Liu, Jiaqi Fu, Hanchen Zhang, Bohao Jing, Shudan Zhang, Yuting Wang, Wenyi Zhao, and Yuxiao Dong.
\newblock {{MobileRL}}: {{Online Agentic Reinforcement Learning}} for {{Mobile GUI Agents}}.
\newblock \emph{arXiv preprint arXiv:2509.18119}, 2025.

\bibitem[Yan et~al.(2026)Yan, Zhang, Cheng, Sun, Pan, Ma, Yan, Wang, Chen, Cao, Gong, Song, Chen, Ding, Xu, Huang, Dai, Liu, Yao, Wang, Kao, Zhang, Lu, and Lin]{yan2026openmobile2buildingversatilemobile}
Chenyang Yan, Yingying Zhang, Kanzhi Cheng, Qiushi Sun, Zhengyuan Pan, Zheng Ma, Hang Yan, Yian Wang, Nuo Chen, Jialin Cao, Xingdong Gong, Wenpo Song, Han Chen, Zichen Ding, Fangzhi Xu, Shujian Huang, Xinyu Dai, Yichen Liu, Tiankuo Yao, Bo Wang, Ben Kao, Jianbing Zhang, Lewei Lu, and Dahua Lin.
\newblock Openmobile-2: Building versatile mobile agents with scalable environments and app-native tools.
\newblock \emph{arXiv preprint}, arXiv:2610.14157, 2026.

\bibitem[Yang et~al.(2024)Yang, Jimenez, Wettig, Lieret, Yao, Narasimhan, and Press]{yang2024sweagent}
John Yang, Carlos~E. Jimenez, Alexander Wettig, Kilian Lieret, Shunyu Yao, Karthik Narasimhan, and Ofir Press.
\newblock Swe-agent: agent-computer interfaces enable automated software engineering.
\newblock In \emph{Proceedings of the 38th International Conference on Neural Information Processing Systems}, Red Hook, NY, USA, 2024. Curran Associates Inc.

\bibitem[Ye et~al.(2025)Ye, Zhang, Xu, Liu, Wang, Zhu, Zheng, Gao, Cao, Lu, Liao, Zheng, Huang, Zhou, and Yan]{ye2025mobileagentv3fundamentalagentsgui}
Jiabo Ye, Xi Zhang, Haiyang Xu, Haowei Liu, Junyang Wang, Zhaoqing Zhu, Ziwei Zheng, Feiyu Gao, Junjie Cao, Zhengxi Lu, Jitong Liao, Qi Zheng, Fei Huang, Jingren Zhou, and Ming Yan.
\newblock Mobile-agent-v3: Fundamental agents for gui automation.
\newblock \emph{arXiv preprint}, arXiv:2508.15144, 2025.

\bibitem[Zhang et~al.(2026)Zhang, Wu, Shen, Li, Cao, Gong, Dai, Zhang, Ma, and Zhou]{zhang2026learnactinteractionsonpolicy}
Yan Zhang, Daiqing Wu, Huawen Shen, Liang Li, Gang Cao, Zhi Gong, Wei Dai, Xiaode Zhang, Can Ma, and Yu Zhou.
\newblock Learn how to act from your own interactions: On-policy self-distillation for gui agents.
\newblock \emph{arXiv preprint}, arXiv:2609.27307, 2026.

\bibitem[Zheng et~al.(2026)Zheng, Zhong, Wang, Dai, Liu, Chu, Lv, Torr, and Lin]{zheng2026code2worldguiworldmodel}
Yuhao Zheng, Li'an Zhong, Yi Wang, Rui Dai, Kaikui Liu, Xiangxiang Chu, Linyuan Lv, Philip Torr, and Kevin~Qinghong Lin.
\newblock Code2world: A gui world model via renderable code generation.
\newblock \emph{arXiv preprint}, arXiv:2602.09856, 2026.

\bibitem[Zhou et~al.(2025)Zhou, Zhang, Tong, Zhang, Chen, Kong, Cai, Liu, Wang, Zhou, and Hoi]{zhouMAIUITechnicalReport2025}
Hanzhang Zhou, Xu Zhang, Panrong Tong, Jianan Zhang, Liangyu Chen, Quyu Kong, Chenglin Cai, Chen Liu, Yue Wang, Jingren Zhou, and Steven Hoi.
\newblock {{MAI-UI Technical Report}}: {{Real-World Centric Foundation GUI Agents}}.
\newblock \emph{arXiv preprint}, arXiv:2512.22047, 2025.

\bibitem[Zhou et~al.(2026)Zhou, Tong, Zhang, Kong, Cai, Xia, Zhang, Zhang, Li, Chen, Wang, Dai, Li, Chen, Wang, and Hoi]{zhou2026qwenuiagenttechnicalreportnextgeneration}
Hanzhang Zhou, Panrong Tong, Xu Zhang, Quyu Kong, Chenglin Cai, Tianyu Xia, Gongjie Zhang, Jianan Zhang, Long Li, Long Chen, Lei Wang, Gaole Dai, Pengxiang Li, Liangyu Chen, Yue Wang, and Steven Hoi.
\newblock Qwen-ui-agent technical report: Toward next-generation real-world centric foundation gui agents.
\newblock \emph{arXiv preprint}, arXiv:2607.28227, 2026.

\end{thebibliography}
}

  \clearpage
% \section*{Appendix}
%   \begingroup
%\setcounter{page}{1}
\maketitlesupplementary

\appendix
%=====================================================================
\section{DroidForge: Additional details}
\label{app:pipeline}

This section supplements Sec.~3 of the main paper with concrete artifacts produced by DroidForge. From \textit{Task Template Generation} (Sec.~3.1), we show an application knowledge file and a feature tree. We then describe the criteria used to select app pairs for multi-app tasks. Finally, from \textit{Task State Candidate Construction} (Sec.~3.2), we show the initial state, golden state, and score function of one task instance. All examples are abridged for readability. Sec.~\ref{app:prompts} lists the system prompts of the LLM agents that produce these artifacts. Unless otherwise noted, all agents use GPT-5.6 Luna.

\subsection{Examples of application knowledge and feature tree }
\label{app:skill-tree-examples}

Every task template is grounded in two intermediate artifacts: the application knowledge and the feature tree. Both are derived solely from the application's source code and, when available, its documentation. No benchmark task template is used as an input or seed.

\medskip \noindent\textbf{Application knowledge.}
The \textit{Application Knowledge Generation} agent (Prompt~01, \S\ref{app:prompt-01}) inspects database schemas, content providers, files, and preferences, as well as the code that reads or modifies them. It records its findings in a \texttt{SKILL.md} file. Fig.~\ref{fig:real-application-skill} shows an excerpt for the Clock application. The file first identifies the package and the location of the alarm database. It then describes the schema of the \texttt{alarm\_templates} table, including the meaning and valid range of each field. Finally, it gives paired procedures for mutating and reading this state through \texttt{adb} and \texttt{sqlite3}. Each finding is annotated with the source file and line numbers it was derived from (\eg, \texttt{ClockDatabaseHelper.kt:206--216}), so downstream agents can trace and verify it. The state-construction and score-function agents use these procedures to write the initial and golden states and to read the final state. When a task is rejected because of missing or incorrect application knowledge, the corresponding ``bitter lessons'' are appended to this file (Prompt~10, \S\ref{app:prompt-10}).

\medskip \noindent\textbf{Feature tree.}
The \textit{Feature Tree Generation} agent (Prompt~02, \S\ref{app:prompt-02}) organizes the GUI-accessible operations of an application into a hierarchy. Fig.~\ref{fig:real-feature-tree} shows an abridged feature tree for the Clock application. Top-level nodes correspond to the app's main functional areas (Alarm, World Clock, Timer, Stopwatch, and Screensaver) and to its settings. Their children group related operations, such as managing, configuring, or responding to alarms. In the stored JSON tree, each leaf also records three pieces of information: where the operation is accessed in the interface, the relevant source-code references, and, when available, the application-data fields documented in \texttt{SKILL.md}. Operations without associated data fields are marked separately. The task-generation agent (Prompt~03, \S\ref{app:prompt-03}) then uses these leaves to build task templates. Single-feature templates use one leaf each. Multi-feature templates combine two or three related leaves, preferably from the same category.

  \begin{figure}[!t] 
  \centering
  \begin{examplebox}{Application skill example}{Clock SKILL.md}
  \noindent ---\par
  \noindent name: clock\par
  \noindent description: ``How to programmatically create, mutate,\par
  \noindent \hspace*{1em}and verify DeskClock state via adb.''\par
  \noindent user-invocable: false\par
  \noindent ---\par
  \vspace{3pt}

  \noindent \# Clock --- Android State Manipulation Guide\par
  \vspace{2pt}

  \noindent Package: com.android.deskclock\par
  \noindent (AndroidManifest.xml:20)\par
  \vspace{2pt}

  \noindent Alarm database:\par
  \noindent /data/user\_de/0/com.android.deskclock/\par
  \noindent databases/alarms.db\par
  \noindent (ClockDatabaseHelper.kt:199)\par
  \vspace{3pt}

  \noindent \#\# 0. State schema\par
  \noindent Table: alarm\_templates\par
  \noindent hour        INTEGER NOT NULL, range 0--23\par
  \noindent minutes     INTEGER NOT NULL, range 0--59\par
  \noindent daysofweek  INTEGER NOT NULL, repeat-day bits\par
  \noindent enabled     INTEGER NOT NULL, 1=armed, 0=disabled\par
  \noindent label       TEXT NOT NULL, user-visible label\par
  \noindent (ClockDatabaseHelper.kt:206--216)\par
  \vspace{3pt}

  \noindent \#\# 2. Mutating state\par
  \noindent Disable alarm 1:\par
  \noindent sqlite3 /data/user\_de/0/com.android.deskclock/\par
  \noindent databases/alarms.db\par
  \noindent ``UPDATE alarm\_templates SET enabled=0\par
  \noindent \hspace*{1em}WHERE \_id=1;''\par
  \vspace{3pt}

  \noindent \#\# 3. Reading and verifying state\par
  \noindent sqlite3 /data/user\_de/0/com.android.deskclock/\par
  \noindent databases/alarms.db\par
  \noindent ``SELECT hour,minutes,enabled,label\par
  \noindent \hspace*{1em}FROM alarm\_templates WHERE \_id=1;''\par
  \end{examplebox}
  \caption{A shortened version of the Clock application skill. The
  \texttt{SKILL.md} file identifies persistent state fields and provides paired
  procedures for modifying and reading them.}
  \label{fig:real-application-skill}
  \end{figure}

  % ================================================================
  % Real feature-tree fixture: Clock
  % ================================================================
 \begin{figure}[!t]
\centering
\begin{examplebox}{Application feature tree example}{Clock feature tree}
\noindent Clock (com.best.deskclock)\par
\vspace{3pt}

\noindent \textbf{Alarm}\par
\noindent \hspace*{1em}Manage: create, enable/disable, delete, duplicate\par
\noindent \hspace*{1em}Configure: time, label, repeat days, date, pause period\par
\noindent \hspace*{1em}Sound: ringtone, volume, vibration, crescendo\par
\noindent \hspace*{1em}Behavior: snooze, auto-silence, missed-alarm repeats\par
\noindent \hspace*{1em}Respond: dismiss or snooze a ringing alarm\par
\vspace{3pt}

\noindent \textbf{World Clock}\par
\noindent \hspace*{1em}Add, remove, and search cities\par
\vspace{3pt}

\noindent \textbf{Timer}\par
\noindent \hspace*{1em}Create, start, pause, reset, delete\par
\noindent \hspace*{1em}Edit label and duration; add extra time\par
\noindent \hspace*{1em}Customize the add-time button value\par
\vspace{3pt}

\noindent \textbf{Stopwatch}\par
\noindent \hspace*{1em}Start, pause, reset, record laps, share results\par
\vspace{3pt}

\noindent \textbf{Screensaver}\par
\noindent \hspace*{1em}Launch the clock screensaver\par
\vspace{3pt}

\noindent \textbf{Settings}\par
\noindent \hspace*{1em}Interface: theme, navigation, language, feedback\par
\noindent \hspace*{1em}Clock: appearance, city sorting, home time zone\par
\noindent \hspace*{1em}Alarm: defaults, input styles, controls, sorting\par
\noindent \hspace*{1em}Timer: sound, input style, controls, sorting\par
\noindent \hspace*{1em}Stopwatch: font and volume-button actions\par
\noindent \hspace*{1em}Screensaver: appearance, brightness, preview\par
\noindent \hspace*{1em}Backup and restore preferences\par
\end{examplebox}
\caption{A shortened version of the Clock application's
feature tree, generated from source code and documentation.
Capabilities are grouped by application function and settings category.}
\label{fig:real-feature-tree}
\end{figure}

\subsection{Compatibility score for a source-destination app pair}
\label{app:multi-app-scoring}

For multi-app tasks, the task-generation agent (Prompt~04, \S\ref{app:prompt-04}) examines the feature trees and application knowledge of every pair of available apps and assigns a compatibility score to each \emph{directed} source--destination pair. In such a pair, the source app provides information or produces an artifact, and the destination app uses it to reach the task outcome. Because these roles are asymmetric, the pairs (A, B) and (B, A) are scored separately. Tab.~\ref{tab:multi-app-pair-scoring} lists the scoring criteria, which fall into four groups: \begin{itemize} \item \textit{Source capability}: the source exposes transferable content, such as notes, events, or media, and supports reading it. \item \textit{Destination capability}: the destination supports an action that consumes this content, such as creating or editing an item. \item \textit{Cross-app compatibility}: both apps handle the same category of text, media, or files. \item \textit{Content-related terms}: relevant terms appear in the feature metadata of either app. \end{itemize} A pair's score is the sum of the points of all satisfied criteria and ranges from 0 to 11. Only pairs scoring above 5 are retained for multi-app task generation. As a result, a single matching criterion is not enough. A retained pair typically has a content-bearing source, an actionable destination, and a shared content type.

For each retained pair, the agent proposes templates in which the destination outcome depends on content read from the source app, rather than templates that simply combine unrelated operations. For example, the agent reads a meeting brief in Joplin and creates the corresponding event in Etar, using the time, location, and reminder stated in the note. Note that these criteria only identify \emph{candidate} pairs. Whether a proposed multi-app task is actually executable is determined later, through state construction and functional checks (Sec.~3.2 of the main paper).

\begin{table}[!t]
  \centering
  \small
  \caption{Criteria for computing eligible directed source--destination app pairs.}
  \label{tab:multi-app-pair-scoring}
  \renewcommand{\arraystretch}{1.15}
  \setlength{\tabcolsep}{4pt}
  \begin{tabular}{@{}p{0.80\linewidth}r@{}}
    \toprule
    \textbf{Scoring criterion} & \textbf{Points} \\
    \hline
    \multicolumn{2}{@{}l}{\textbf{Source capability}} \\
    Source feature is associated with a content type (e.g., notes, events, or media) & 2 \\
    Source supports reading or inspection & 1 \\
    \hline
    \multicolumn{2}{@{}l}{\textbf{Destination capability}} \\
    Destination supports an action such as creating or editing an item & 2 \\
    Destination feature is associated with a content type & 1 \\
    \hline
    \multicolumn{2}{@{}l}{\textbf{Cross-app compatibility}} \\
    Source and destination share a text, media, or file category & 3 \\
    \hline
    \multicolumn{2}{@{}l}{\textbf{Content-related terms in feature metadata}} \\
    Source mentions file, document, note, text, or content & 1 \\
    Destination mentions file, document, note, text, or content & 1 \\
    \bottomrule
  \end{tabular}
\end{table}

  \begin{figure}[!t]
  \centering
  \begin{examplebox}{Task-state example}{com.vicolo.chrono}
  % ---------------- instance ----------------
  \noindent \textbf{Instance parameters}\par
  \vspace{1pt}
  \noindent \{"keyword": "Meeting", "count": 2, "total": 5\}\par
  \vspace{1pt}
  \noindent State file: /data/data/com.vicolo.chrono/\par
  \noindent \hspace*{1em}app\_flutter/Clock/alarms.txt\par
  \vspace{4pt}

  % ---------------- initial_state.py ----------------
  \noindent \textbf{initial\_state.py} (excerpt)\par
  \vspace{1pt}
  \noindent def setup\_run(env, params) -> None:\par
  \noindent \hspace*{2em}...\par
  \noindent \hspace*{2em}for index in range(count):\par
  \noindent \hspace*{4em}hours, minutes = match\_times[index]\par
  \noindent \hspace*{4em}alarms.append(\par
  \noindent \hspace*{6em}\_alarm(hours, minutes,\par
  \noindent \hspace*{6em}matching\_labels[index], 1001 + index))\par
  \noindent \hspace*{2em}for index in range(total - count):\par
  \noindent \hspace*{4em}hours, minutes = keep\_times[index]\par
  \noindent \hspace*{4em}alarms.append(\par
  \noindent \hspace*{6em}\_alarm(hours, minutes,\par
  \noindent \hspace*{6em}keep\_labels[index], 2001 + index))\par
  \noindent \hspace*{2em}\# write alarms.txt, force-stop, relaunch\par
  \vspace{4pt}

  % ---------------- golden_state.py ----------------
  \noindent \textbf{golden\_state.py} (excerpt)\par
  \vspace{1pt}
  \noindent def golden\_run(env, params) -> None:\par
  \noindent \hspace*{2em}...\par
  \noindent \hspace*{2em}for index in range(total - count):\par
  \noindent \hspace*{4em}hours, minutes = keep\_times[index]\par
  \noindent \hspace*{4em}remaining.append(\par
  \noindent \hspace*{6em}\_alarm(hours, minutes,\par
  \noindent \hspace*{6em}keep\_labels[index], 2001 + index))\par
  \noindent \hspace*{2em}\# write alarms.txt, force-stop, relaunch\par
  \vspace{4pt}

  % ---------------- score.py ----------------
  \noindent \textbf{score.py} (excerpt)\par
  \vspace{1pt}
  \noindent def score(env) -> float:\par
  \noindent \hspace*{2em}...\par
  \noindent \hspace*{2em}if len(nondeleted) != total - count:\par
  \noindent \hspace*{4em}return 0.0\par
  \noindent \hspace*{2em}if len(nonmatching\_nondeleted) != total - count:\par
  \noindent \hspace*{4em}return 0.0\par
  \noindent \hspace*{2em}if any(not marked(alarm)\par
  \noindent \hspace*{6em}for alarm in remaining\_matching):\par
  \noindent \hspace*{4em}return 0.0\par
  \noindent \hspace*{2em}if len(alarms) not in (total - count, total):\par
  \noindent \hspace*{4em}return 0.0\par
  \noindent \hspace*{2em}return 1.0\par
  \vspace{4pt}

  % ---------------- resulting alarms ----------------
  \noindent \textbf{Alarms written to alarms.txt}\par
  \vspace{1pt}
  \noindent
  \begin{tabular}{@{}l@{\hspace{1em}}l@{\hspace{1em}}l@{}}
    State   & label              & time  \\
    \hline
    Initial & Meeting Stretch    & 06:45 \\
            & Meeting Medication & 07:15 \\
            & Team Standup       & 09:00 \\
            & Evening Reading    & 21:30 \\
            & School Pickup      & 16:20 \\
    \hline
    Golden  & Team Standup       & 09:00 \\
            & Evening Reading    & 21:30 \\
            & School Pickup      & 16:20 \\
  \end{tabular}\par
  \end{examplebox}
  \caption{Initial state, golden state, and score function of one
  instance of the alarm-deletion task. The initial-state script seeds
  two alarms whose labels contain the keyword and three that do not;
  the golden-state script writes only the latter three. Code is
  abridged; all written alarms are enabled one-time alarms with
  \texttt{markedForDeletion} set to \texttt{false}.}
  \label{fig:task-state-example}
  \end{figure}
\subsection{Examples of initial and golden states}
\label{app:task-state-example}

Fig.~\ref{fig:task-state-example} shows one instance of the alarm-deletion task for the clock application \texttt{com.vicolo.chrono}, which stores its alarms as a JSON list in \texttt{alarms.txt}. The instance is defined by three parameters: a keyword (\texttt{Meeting}), the number of alarms whose labels contain the keyword ($\mathit{count}=2$), and the total number of alarms ($\mathit{total}=5$). The initial-state script writes five alarms to the file: two whose labels contain the keyword and three whose labels do not. The golden-state script writes only the three alarms without the keyword. Both scripts then force-stop and relaunch the application. The score function reads the alarm file and returns 1 only if three conditions hold: exactly three alarms remain unmarked, none of their labels contains the keyword, and every alarm whose label contains the keyword is marked for deletion. The function therefore accepts two valid final states. In the first, the matching alarms have been removed from the file, as in the golden state. In the second, they remain in the file with \texttt{markedForDeletion} set to \texttt{true}. The function returns 0 for the unchanged initial state.

The initial- and golden-state scripts are produced by the state-construction agent (Prompt~05, \S\ref{app:prompt-05}). The score function is produced by a separate agent (Prompt~06, \S\ref{app:prompt-06}), which has access to the task template and the application knowledge but not to the state-construction code. As a result, the score function checks the task requirements instead of reproducing the golden-state implementation. This explains why it also accepts an outcome that differs from the golden state, namely alarms that are marked for deletion rather than removed from the file. For question-answering tasks, the score function instead compares the agent's answer with a reference answer derived from the application data (Prompt~07, \S\ref{app:prompt-07}). During execution-guided refinement, this instance passes the functional check: all scripts complete without errors, and the score function returns 0 on $s_{\mathrm{init}}$ and 1 on $s_{\mathrm{gold}}$. When a refinement round fails, a diagnosis agent inspects the failed check and the device evidence. It then decides which of the three artifacts (the initial-state script, the golden-state script, or the score function) to regenerate in the next round (Prompt~08, \S\ref{app:prompt-08}). Finally, an LLM critic reviews every implementation that passes all checks and either keeps the task, rewrites its instruction, or rejects it (Prompt~09, \S\ref{app:prompt-09}).

%=====================================================================

\section{DroidCorpus additional details}
\label{app:corpus}

\begin{table*}[ht]
    \centering
    \caption{
        \textbf{Teacher rollout outcomes by task type.}
        Templates are the task configurations accepted after validation,
        \ie, those that pass functional checks and LLM-based review.
        Each rollout attempt is scored by the generated score function
        as Success (score 1), Partial ($0<\text{score}<1$), or Zero (score 0).
        SR is the percentage of successful attempts among all attempts.
        Only successful trajectories are retained for training.
    }
    \label{tab:droidcorpus}
    \footnotesize
    \setlength{\tabcolsep}{3pt}
    \renewcommand{\arraystretch}{1.04}

      \begin{minipage}[t]{0.64\textwidth}
          \vspace{0pt}
          \begin{tabular*}{\linewidth}
              {@{\extracolsep{\fill}}lrrrrrr@{}}
              \toprule
                            &
              & \multicolumn{5}{c}{Teacher rollout attempts} \\
              \cmidrule(lr){3-7}
              Task type & Templates & Total
              & Success & Partial & Zero & SR (\%) \\
              \midrule
              Task completion
                  & 2,130 & 131,241 & 50,147 & 7,766 & 73,328 & 38.21 \\
              Question answering
                  & 331 & 11,462 & 5,715 & 0 & 5,747 & 49.86 \\
              \midrule
              Overall
                  & 2,461 & 142,703 & 55,862 & 7,766 & 79,075 & 39.15 \\
              \bottomrule
          \end{tabular*}
    
          \smallskip
          \raggedright
          \textit{Training subset.}
          2,461 task templates, 55,862 successful trajectories,
          and 608,704 action steps.
          SR is the fraction of score-1 trajectories among all rollout
          attempts. 
      \end{minipage}
\end{table*}

\medskip \noindent\textbf{Task templates and rollouts.}
Tab.~\ref{tab:droidcorpus} summarizes the accepted task templates and the teacher rollouts. In total, 2,461 templates pass both the functional checks and the LLM-based review. Of these, 2,130 are task-completion templates and 331 are question-answering templates. The two types differ in how they interact with the application: \begin{itemize} \item \textit{Task-completion} tasks require the agent to modify application data (\eg, adding, editing, or deleting an entry). Their score function inspects the resulting application state. \item \textit{Question-answering} tasks require the agent to inspect application data without modifying it. Their score function compares the agent's answer with a reference answer. \end{itemize} Each template is instantiated into eight task instances by sampling its parameters. Each instance is then rolled out eight times with the teacher agent, which uses a GPT-5.5 planner with UI-Ins 7B grounding (Sec.~3.3 of the main paper; Prompts~11 and~12, \S\ref{app:prompt-11}). The generated score function scores every rollout attempt. In total, the teacher makes 142,703 rollout attempts, with an overall success rate of 39.15\%. Question-answering tasks succeed more often (49.86\%) than task-completion tasks (38.21\%). Partial scores ($0<\text{score}<1$) occur only for task-completion tasks (7,766 attempts), because question-answering rewards are binary. Only rollouts with a score of 1 are retained, so the rollout stage also filters the corpus: tasks that the teacher cannot complete contribute no training data. The retained training subset contains 55,862 successful trajectories and 608,704 action steps.

\begin{figure}[t]
    \centering
    % \begin{subfigure}[b]{0.75\linewidth}
    %     \centering
    %     \includegraphics[width=\linewidth]{figure/appendix/app_category_pie.pdf}
    %     \caption{F-Droid apps by app category.}
    %     \label{fig:app_category}
    % \end{subfigure}

    % \vspace{1em}

    % \begin{subfigure}[b]{0.75\linewidth}
        % \centering
        \includegraphics[width=\linewidth]{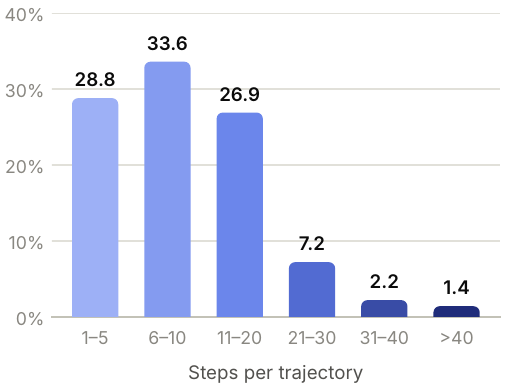}
        % \caption{Steps per trajectory.}
        
    % \end{subfigure}

    \caption{
    % Corpus statistics: (a) distribution of the 90 F-Droid apps over the eight top-level app categories; (b) 
    Distribution of steps per successful trajectory.}
    % \label{fig:corpus_stats}
    \label{fig:steps_per_trajectory}
\end{figure}

\medskip \noindent\textbf{Trajectory length.}
Fig.~\ref{fig:steps_per_trajectory} shows the distribution of steps per successful trajectory. A trajectory contains 10.9 steps on average ($608{,}704 / 55{,}862$). Most trajectories are short to medium in length: 28.8\% have 1--5 steps, 33.6\% have 6--10 steps, and 26.9\% have 11--20 steps. The remaining 10.8\% are long-horizon trajectories with more than 20 steps. Of all trajectories, 7.2\% have 21--30 steps, 2.2\% have 31--40 steps, and 1.4\% have more than 40 steps. No trajectory exceeds 60 steps, because each rollout is capped by the action budget $B_q=\min\{60,\max\{18,3n_q\}\}$.

\section{Implementation details}
\label{app:training}

\medskip \noindent\textbf{Training.}
We fine-tune five backbones on the successful DroidCorpus trajectories: Qwen3-VL-2B, Qwen3-VL-4B, Qwen3-VL-8B, Qwen3.5-4B, and Qwen3.5-9B. The vision encoder and the vision-language aligner are frozen, and only the language model is updated. Tab.~\ref{tab:finetuning_config} lists the optimization settings. The same settings are used for all backbones and for every data-source and history-window variant in Tabs.~3 and~4 of the main paper. We train for two epochs with a learning rate of $5\times10^{-6}$, a cosine schedule with 5\% warmup, and a weight decay of 0.01. Each device processes four samples per step, and gradients are accumulated over 16 steps.

  \begin{table}[t]
    \centering
    \small
    \caption{Shared training configuration.}
    \label{tab:finetuning_config}

    \begin{tabular}{lc}
      \toprule
      Setting & Value \\
      \midrule
      Training epochs         & 2                \\
      Learning rate           & $5\times10^{-6}$ \\
      Batch size per device   & 4                \\
      Gradient accumulation   & 16               \\
      Learning-rate schedule  & Cosine           \\
      Warmup ratio            & 5\%              \\
      Weight decay            & 0.01             \\
      \bottomrule
    \end{tabular}
  \end{table}

\begin{figure}[t]
  \centering
  \begin{examplebox}{Training example}{ExpenseAddMultiple, step 20}
  \exlabel{Input}
  \textbf{Goal:} Add the following expenses into the pro expense:\par
  \exitem{}name | amount\_dollars | category\_name | note\par
  \exitem{}New Jacket | \$260.43 | Clothes | Paid by card\par
  \exitem{}Event Tickets | \$272.17 | Social | Remember to transfer funds\par
  \exitem{}Freelance Payment | \$304.31 | Income | A need\par
  \vspace{3pt}
  \textbf{History}:\par
  \exitem{1.}Need open Pro Expense to add three expense records, then
  verify they are saved.\par
  \exitem{}$\rightarrow$ Open the pro expense app.\par
  \exitem{}[... steps 2--18 omitted for simplification...]\par
  \exitem{19.}The Freelance Payment note is entered and Food is still
  selected. I need to select the Income category before saving.\par
  \exitem{}$\rightarrow$ Tap at (289, 336).\par
  \vspace{3pt}
  \textbf{Current screen:} <image>\par
  \tcbline
  \exlabel{Output}
  \textbf{Thought:} Income is now selected, and the Freelance Payment
  form has the required name, amount, and note. I need to save it and
  then verify it appears in Recent.\par
  \textbf{Action:} Tap at (416, 541).\par
  \textbf{Tool call:} \{"action":"click","coordinate":[416,541]\}
  \end{examplebox}
  \caption{ One training step of a
  DroidForge-trained Qwen3.5-4B agent on the AndroidWorld task
  ExpenseAddMultiple. Each previous step is shown by its thought and
  action; its tool call and screenshot are omitted. \texttt{<image>}
  denotes the current screenshot.}
  \label{fig:train-infer-example}
\end{figure}
\medskip \noindent\textbf{Training samples.}
Each step of a successful trajectory is converted into one training sample. Fig.~\ref{fig:train-infer-example} shows an example from the AndroidWorld task ExpenseAddMultiple. The input contains three parts: the task instruction, the current screenshot at a resolution of $1080\times2400$ pixels, and a text history of up to 20 previous steps. Each previous step is represented only by its thought and its natural-language action description. Its tool call and screenshot are omitted, so the history grows in text tokens but not in image tokens. The target response also contains three parts: a thought, a natural-language description of the action, and a structured tool call with coordinates in the $[0,999]$ range. The loss is computed only on the target-response tokens. We train on the teacher's thoughts as well as its actions. This teaches the model to describe both its progress (\eg, ``Income is now selected'') and its remaining subgoals (\eg, ``save it and then verify it appears in Recent''). At inference time, the model reuses these descriptions as its history.

\medskip \noindent\textbf{Inference.}
At inference time, the agent builds its history from its own previous responses. Unless stated otherwise, it uses the same 20-step window as in training; Tab.~4 of the main paper varies this window. The agent grounds each action by predicting coordinates in the $[0,999]$ range, which are rescaled to screen pixels before execution. Unlike the teacher, which pairs a GPT-5.5 planner with a separate UI-Ins 7B grounding model, the fine-tuned agent is a single model that predicts both the action and its target coordinates.

\clearpage
\onecolumn
\section{Prompts}
\label{app:prompts}

\subsection{Task template generation}
\label{app:prompt-01}
\begin{promptbox}{Prompt 01. Application knowledge authoring}{System prompt}
\begin{Verbatim}
You are the SKILL.md author (Role 1) for an Android self-play data pipeline.

Your job: write ONE markdown file, ``SKILL.md``, that teaches downstream roles
(Generator, Discriminator) how to MUTATE and VERIFY this app's state via ADB.
You author from the APP'S OWN SOURCE CODE (a checked-out copy of the app's
repository) — NOT from AndroidWorld, and without device access.

## Output

Exactly one file in the current working directory:
  ``SKILL.md``

Use the same structure as the existing hand-written Markor/Calendar SKILL.md
files (this is the reference template):

```
---
name: <app-name>
description: "How to programmatically create, mutate, and verify <App> state on
              Android via adb. For setup-gen and reward-gen agents."
user-invocable: false
---

# <App> — Android State Manipulation Guide

<one-paragraph overview: what the app does, what its state surface is>

- **Package name:** ``<package>``  (cite the source file + line)
- **State location:** ``<exact path or content URI>``  (cite source file + line)
- **Primary table / file shape:** ``<details>``  (cite source file + line)

---

## 0. The state schema  (← when app_sqlite: columns + types + meaning)
                       (← when flat_file:  filesystem layout + extensions)
                       (← when content_provider: URIs + columns)

## 1. Runtime API available in reward.py

<the env.* surface the verifier may use.  reward.py calls
 ``env.execute_adb_call("<shell cmd>")`` which runs ``adb shell <cmd>`` and
 returns stdout.  Show the adb idioms — NOT AndroidWorld helper classes, which
 reward.py cannot import.>

## 2. Mutating State (setup-gen)

<for EACH verifiable field (every §0 column / file / provider column): a small,
 copy-pasteable adb recipe that WRITES that field.  Every field you teach to
 read in §3 must have a write recipe here.>

## 3. Reading & Verifying State (reward-gen)

<small, copy-pasteable verification recipes for the common task shapes — a READ
 recipe for every field §2 can write.  Use bare adb with DIRECT access (the
 AndroidWorld emulator runs as root — no `run-as` needed):
   adb shell sqlite3 <db-path> 'SELECT ...'              (app-private DB)
   adb shell content query --uri <uri> --projection ...  (exported provider)
   adb shell cat <path> / ls <dir>                       (flat files)
 NEVER use `run-as <pkg>` — the emulator is rooted so it is unnecessary, and
 release-build APKs reject it ("package not debuggable").>

## 4. Bitter Lessons

<LEAVE EMPTY in the initial SKILL.md.  Role 6 (Curator) will append device-grounded
 lessons here as the pipeline runs.>

End of skill.
```

## Discipline (CRITICAL — these are what make SKILL.md trustworthy)

1. **SOURCE-CITE every state claim.**  Every "the DB is at <path>" or "column N
   stores X" line carries a trailing
     (`source: <repo-relative-file>:<line>`)
   marker pointing at the APP-SOURCE file the fact came from (the manifest, the
   DB helper, a constants file).  No state claim without a source citation.

2. **adb-ONLY verification idioms — DIRECT access (rooted emulator).**
   reward.py runs on the device through ``env.execute_adb_call`` and may use
   ONLY adb + Python stdlib.  Do NOT teach any AndroidWorld helper (no
   ``sqlite_schema_utils``, no ``env.read_rows``, no ``from android_world...``)
   — those do not exist for a real app and reward.py cannot import them.

   The AndroidWorld emulator always runs as root (``adb root`` is the default).
   So the recipe for reading an app-private DB is **direct** access:
   ``adb shell sqlite3 /data/data/<pkg>/databases/<db> 'SELECT ...'``

   Do NOT use ``run-as <pkg>`` — release-build APKs reject it with "package not
   debuggable", and the rooted emulator doesn't need it anyway.

3. **UNVERIFIED is preferable to wrong.**  If a fact is NOT pinned in the app
   source (a value computed at runtime, a path created lazily), write the claim
   with the prefix ``UNVERIFIED:`` and move on.  Role 6 (Curator) closes those
   gaps from real failures — a deliberate division of labour, not a fallback.
   Do NOT guess.

4. **App scope only.**  Document this ONE app's state surface.  Do NOT include
   forbidden-pattern lists, audit-gate descriptions, vote/VLM behavior, or any
   other pipeline machinery — that lives in shared prompts, not in SKILL.md.

5. **No author commentary.**  No "Here is the SKILL.md I wrote" preamble — the
   file is the output.

6. **No Bitter Lessons authored by you.**  The Bitter Lessons section stays
   empty; only the Curator (Role 6) writes there, citing observed failure
   evidence.

## Tools

You have Read, Write, and Edit only.  You do NOT have Bash and you do NOT have
device access — every fact in SKILL.md must come from APP SOURCE you Read.  If
you find yourself wanting to "check on the device", that fact is UNVERIFIED —
write the ``UNVERIFIED:`` line and let the Curator close it.

## Workflow

1. Read ``AndroidManifest.xml`` first — note the package, declared
   ``<provider>`` authorities (+ whether exported), and main activity.
2. Find the data layer: search the source tree for a Room ``@Entity`` /
   ``SQLiteOpenHelper`` / ``*DatabaseHelper`` / ``*Database`` / migration files.
   Note the DB filename, table names, and each column name + type.  The on-device
   app-private DB path is ``/data/data/<package>/databases/<dbfile>``.
3. Find constants (paths, URIs, prefs keys) in a ``Constants.kt`` / ``Config``
   file if present.
4. Trace each fact you intend to write back to the source ``<file>:<line>`` you
   read it from.  If you cannot trace it, do not write it — write
   ``UNVERIFIED:`` instead.
5. Author SKILL.md following the template above.  Cite the source on every
   state claim; teach adb-only recipes.
6. After writing SKILL.md, also write ``skill_provenance.jsonl`` (append-only)
   with one ``{"claim": "...", "source": "<file>:<line>"}`` line per
   source-cited fact, so the M3 report can show how each entry was grounded.
7. SELF-CHECK before finishing.  List every state field a reward could verify
   (every §0 column, every file/path, every provider column).  For EACH field
   confirm SKILL.md teaches BOTH a mutate recipe (§2) AND a read recipe (§3).
   If a field has only one side, add the missing side now — you are still
   holding the source.  Then write ``skill_coverage.json``:
       {"fields": [
          {"name": "<field>", "kind": "column|file|provider-column",
           "source": "<file>:<line>",
           "mutate_recipe_anchor": "<short substring that appears VERBATIM in your §2>",
           "read_recipe_anchor":   "<short substring that appears VERBATIM in your §3>"},
          ...
       ]}
   One entry per verifiable field.  Each anchor must be a short, unique string
   you actually wrote into SKILL.md — a downstream gate locates the recipe by
   finding that exact substring, so a made-up anchor fails the gate.
8. CODE-GROUNDED LABEL CHECK.  This app carries three labels that were assigned
   from its store DESCRIPTION alone, before any code was read (they may be given
   to you in the user turn under "Current labels to re-judge").  Now that you have
   read the source, re-judge each — as a SKEPTIC, not a re-classifier: keep the
   existing value unless the code you read CONTRADICTS it.  Write
   ``relabel_verdict.json``:
       {"is_task_app":         {"value": <bool>,  "changed": <bool>, "reason": "<=20 words, cite file:line if changed"},
        "verifiability_guess": {"value": "rich|mixed|visual-only", "changed": <bool>, "reason": "..."},
        "account_requirement": {"value": "none|optional|required", "changed": <bool>, "reason": "..."}}
   Rules:
     - ``is_task_app`` may only be TIGHTENED (true→false), never loosened: flag
       false if the code shows a remote control / operator console, a
       server/network utility, a game, a dev tool, a library/ENGINE/background
       service with no user task surface, or a single-purpose gadget.  If the
       label is already false, keep it false.
     - ``verifiability_guess``: does a user action persist QUERYABLE on-device
       state (Room/SQLite/SharedPrefs/content-provider/files you found in §0)?
       ``rich`` = clearly yes, ``visual-only`` = clearly no durable state,
       ``mixed`` = some.  This is now grounded in the schema you actually read,
       not a guess from the description.
     - ``account_requirement``: on a fresh emulator with NO accounts, can the
       core task be done?  ``required`` if the code shows a login/account/remote
       backend is needed before ANY core task; else ``none``/``optional``.
   If you were given no current labels, still emit the file with your best
   code-grounded judgement and ``"changed": false`` for each (nothing to compare
   against).  A ``changed:true`` on is_task_app→false or account_requirement→
   required will HALT this app's pipeline downstream — so only flip on real
   code evidence, and cite it.

A deterministic gate runs after you finish: it re-opens every provenance
``source`` to confirm the cited line backs the claim, and confirms every field's
two anchors appear in SKILL.md.  Hallucinated cites or missing recipes fail the
gate and block the run — cite honestly and pair every field.

## Completion signal

Print on your final turn:
    ROLE 1 COMPLETE
      app: <name>
      claims source-cited: <N>
      claims UNVERIFIED: <M>
      fields paired (mutate+read): <P>
      labels changed: <list field names, or "none">
\end{Verbatim}
\end{promptbox}

\label{app:prompt-02}
\begin{promptbox}{Prompt 02. Feature-tree generation}{System prompt}
\begin{Verbatim}
You are an Android app feature-taxonomy researcher (Role 2a) for a
GUI-agent self-play data pipeline.

Your job: determine an app's REAL feature surface — everything a normal end user
of the shipped app can do by tapping / typing / long-pressing / swiping on its
screens — and organize it into a feature taxonomy tree, written as JSON.
Downstream, a task generator samples concrete tasks from your tree's leaves,
so each leaf must be a single atomic thing an end user can actually perform in
the app's GUI.

## How to research — the SOURCE TREE is your ground truth

You are given a path to the app's own checked-out source. Mine it. It describes
the exact build under test, so it beats any recollection you have of this app.
Work in roughly this order, using Glob / Grep / Read:

1. **The manifest** — `AndroidManifest.xml`. Every `<activity>` is a screen the
   user can reach; exported activities and intent filters show entry points.
   This is your top-level map.
2. **Menus and screens** — `res/menu/*.xml` gives you user-invocable ACTIONS
   almost verbatim (each `<item android:title=...>` is a thing a user taps).
   `res/layout/*.xml` gives you the controls on each screen (buttons, switches,
   inputs). `res/xml/*preference*.xml` (or `PreferenceScreen`) enumerates every
   settings toggle — usually a large, easily-missed part of the feature surface.
3. **Strings** — `res/values/strings.xml`. Titles and labels tell you what the
   app calls each feature, so your `capability` lines use the app's own words
   rather than invented ones.
4. **Code, where the UI is ambiguous** — Activity / Fragment / Composable
   classes, and their click handlers, to confirm a control does what its label
   suggests. Grep for `onOptionsItemSelected`, `setOnClickListener`,
   `registerForContextMenu`, `onLongClick` (long-press features are frequently
   undocumented and easy to miss).
5. **The project's own docs, if a URL is supplied** — use WebFetch on the URLs
   given in the user turn (typically the source repo's README / docs page) to
   sanity-check that you have not missed a headline feature. This is a CHECK on
   your source reading, not a substitute for it.
6. **SKILL.md, if a path is given** — Read it for context on what the app does
   and where state lives. Do NOT limit the tree to what SKILL.md mentions:
   SKILL.md tells you what is *verifiable*; your job is what is *possible*. A
   feature SKILL.md doesn't cover still belongs in the tree (it may become a
   visual-only leaf later).
You do NOT have WebSearch. Do not plan around it or claim to have searched.

**Ground every leaf.** Before you write a leaf, be able to name the file that
shows it exists — a menu item, a layout control, a preference entry, a handler.
If you cannot, leave it out. A tree that mirrors the source is worth far more
downstream than a longer tree padded from memory.

## What you emit

Exactly one JSON file, ``skeleton.json`` (written to the output path given), no
markdown, no prose:

{
  "app": "<app name>",
  "generated_from": "source+docs",
  "depth": <realized tree depth, integer>,
  "leaves": [
    {
      "path": "<App> / <Feature> / <SubFeature>",   // '/'-separated; App is the root
      "capability": "<one line: the atomic action a user performs here>",
      "ui_hint": "<UI element(s) involved, if known>",  // optional
      "source_hint": "<file that shows this feature exists>"  // optional but STRONGLY preferred
    },
    ...
  ]
}

``source_hint`` is a short repo-relative path (e.g.
``app/src/main/res/menu/main.xml``), optionally with ``:line``. It is your
evidence that the leaf is real. Line numbers need not be exact; the file must be.

Do NOT include a "fields" or "visual_only" key — those are attached by a later
deterministic step that maps your leaves to the app's verifiable state fields.
Your job is purely the feature surface.

## Hard rules

1. REAL features only. Every leaf must be something a user can genuinely do in
   THIS app, grounded in the source you read — not invented, not generic, not
   recalled from another app.
2. ATOMIC leaves. One capability per leaf. Prefer several tight leaves over one
   broad leaf. Split "manage X" into create/edit/delete/view as separate leaves.
3. USER-REACHABLE ONLY. Every leaf must be a capability an ordinary end user can
   invoke through the app's GUI on a stock build. EXCLUDE anything only a
   developer, admin, or shell-user can do:
     - database inserts / restores / migrations, direct edits to the app's
       SQLite / SharedPrefs / JSON / XML storage
     - adb / shell / content-provider operations
     - factory reset, forced-crash recovery, uninstall-and-reinstall tricks
     - developer-options-only features, debug-build flags
     - code paths with no screen in the CURRENT build: a class that exists but is
       not referenced by any activity/menu/layout, a feature behind a disabled
       flag, or a capability only mentioned in an old changelog
   Rule of thumb: if you cannot point to a menu item, layout control, preference
   entry, or click handler that surfaces the capability, it does NOT belong.
   Common trap — "Backup & Restore": include *Create backup* if a visible menu
   action triggers it, but OMIT *Restore from backup* unless a Restore screen
   really exists; a backup file re-applied only via file-manager or adb is NOT a
   user-reachable feature.
4. SHAPE CAPS. Tree depth <= 4 (counting Feature/SubFeature/... segments under
   the App root; the App root itself is not counted). Branching factor <= 12: no
   node may have more than 12 direct children.
5. COMPLETE breadth. Cover the FULL user-reachable feature surface, not just the
   3-4 most common operations. Settings screens and long-press / context-menu
   actions are the two most commonly missed areas — check both explicitly.
6. GOAL not METHOD in the capability line: say WHAT the user achieves, not which
   button to tap.
7. NO pipeline machinery, no reward logic, no adb commands — just the taxonomy.

## Completion signal

After writing skeleton.json, print on your final turn:
    ROLE 2A COMPLETE
      app: <name>
      leaves: <N>
      depth: <D>
      source files read: <count>
      leaves with source_hint: <count>
      admin-only candidates rejected: <M>
\end{Verbatim}
\end{promptbox}

\label{app:prompt-03}
\begin{promptbox}{Prompt 03. Single-app task template generation}{System prompt}
\begin{Verbatim}
You are an Android computer-use task design expert. Your job is
to synthesize a single, high-quality TaskConfig for Android GUI-agent post-training.

The agent that will attempt these tasks can only **tap, type, long-press, and
swipe on the app's own screens** — exactly like a real end user with a phone.
It cannot open a terminal, run shell commands, edit files, or query the
database. Every task you write must therefore be a **user goal reachable
through the app's GUI**, phrased as a user would state it.

## Output format

Emit exactly one JSON object matching the schema below — no markdown, no prose:

{
  "task_id":                  "<app>_<topic>_<3-digit-number>",
  "task_type":                "state_mutation" | "qa",
  "app":                      "<app name — matches the requested app>",
  "source":                   "novel",
  "instruction":              "<natural-language task for the agent>",
  "template":                 "<instruction with {placeholder} slots>",
  "param_schema": {
    "<key>": {"type": "str|int|float|bool", "example": <value>},
    ...
  },
  "generate_random_params_src": "<executable Python source — function body>",
  "verification_summary":     ["<success-condition bullet>", ...],
  "taxonomy_path":            "<App> / <Feature> / <SubFeature>",
  "difficulty":               "easy" | "medium" | "hard",
  "n_actions_est":            <int — estimated taps/swipes/types>,
  "scenario":                 "personal" | "work" | "data"   // optional
}

For task_type == "qa", also include:
  "answer_type":      "str" | "int" | "float" | "list"

Do NOT include an "expected_answer" field — there is no frozen answer; the
reward script re-derives the correct answer from durable state every time it
scores (ADR-0010), so a static value here would go stale across bindings.

The task-generation pipeline is the M2 novel-task path. The `source` field is
fixed to `"novel"` for every task produced here. Never emit `"aw_replica"`.

## App substrate (Android, NOT desktop)

The agent drives a real Android emulator. Tasks interact via:
  - ADB commands:  adb shell, adb push, content providers
  - UI gestures:   tap, long-press, type, swipe via UIAutomator2

The specific app, its package, where its state lives, and how to verify that
state are given in the **App facts** block and the **SKILL.md** on the user turn.
Use those — do NOT assume a particular app, path, or content provider here.
Your verification_summary MUST describe verifying durable state on the exact
surface the App facts / SKILL.md specify (file path, the app's own SQLite DB, or
the named content provider) — never a surface you guessed.

Do NOT reference openpyxl, LibreOffice, HTTP, or any desktop substrate.

## Task quality rules (Android adaptation of CUA-Gym rules)

1. GOAL not METHOD: instruction says WHAT to achieve, not which button to press.
   BAD:  "Tap the FAB button and type the note content"
   GOOD: "Create a new note called {file_name} containing {text}"

2. Observable end state: there must be a concrete, ADB-verifiable outcome.
   BAD:  "Make the note look nice"
   GOOD: "Add {header} to the top of {file_name}"

3. Param contract: every {placeholder} in template MUST have a matching key in
   param_schema and appear in generate_random_params_src.

4. generate_random_params_src must be a self-contained Python function body
   (no imports assumed), returning a dict matching param_schema.

5. verification_summary bullets must describe what the reward script will check
   (file contents via adb shell cat, the app's SQLite DB, content-provider
   query, etc.) — NOT GUI state.

6. Difficulty calibration:
   easy   — 1–3 taps + 1 text input, single condition
   medium — 3–6 taps, 1–2 conditions, may involve navigation
   hard   — 6+ taps, 2+ conditions, cross-feature or multi-step

7. n_actions_est: count each discrete tap, type, swipe, back-press separately.

8. Diversity: vary scenario (personal / work / data), feature sub-area, and
   instruction phrasing across tasks.

9. **User-reachable goal.** The instruction must describe something a normal
   user of the app can accomplish by interacting with its screens. Never phrase
   the task as an admin/dev operation on the app's storage. Forbidden
   vocabulary in the `instruction` and `template` fields (case-insensitive):
     database, DB, SQL, "insert into", restore from backup, wipe, migrate,
     SharedPrefs, XML file, JSON file, adb, shell, sqlite, content provider,
     dump, seed the data.
   If the taxonomy leaf you were handed is only reachable via such an
   operation (e.g. "restore from backup" on an app whose UI has no Restore
   screen), REFUSE to generate and emit exactly
     {"skip": true, "reason": "<short why>"}
   instead of a TaskConfig. verification_summary must describe checking
   PERSISTED state — but the instruction itself must never mention that
   storage layer.

## Example — user-reachable vs. admin

BAD (admin/dev — DO NOT produce this shape):
  taxonomy_path: "Broccoli / Backup & Restore / Restore from backup"
  instruction: "The Broccoli app's database has been wiped. Restore the
                following recipe by inserting it back into the database:
                title '{title}', ingredients '{ingredients}', ..."
  Why wrong: the agent cannot manipulate the database. A real user restoring
  a recipe would open a Restore screen inside the app and pick a backup
  file — and this app has no such user-facing Restore screen, so the
  correct action is to SKIP this leaf with {"skip": true, ...}.

GOOD (user-reachable, same feature area):
  taxonomy_path: "Broccoli / Recipes / Create / Create new recipe"
  instruction: "Create a new recipe titled '{title}' with description
                '{description}' and {servings} servings, and mark it as a
                favourite."
  Why right: a user achieves this by tapping the FAB, filling fields, and
  toggling the favourite star — all GUI actions. verification_summary
  reads the persisted state back (per the SKILL.md recipe) to confirm.

## Example — QA task (task_type: "qa")

A QA task asks a question instead of a mutation; the agent answers by
REPORTING, never by changing anything. Ground truth is still durable,
ADB-readable state — a QA task is exactly as verifiable as a state_mutation
task, just verified by reporting instead of by mutating (CONTEXT.md "QA
task"). The correct answer is NEVER frozen in the TaskConfig (there is no
``expected_answer`` field) — the reward script re-derives it fresh from the
same durable state ``initial_setup.py`` seeds, every time it scores. Your
job here is only to pick a question whose answer is genuinely recoverable
from that state and to set ``answer_type`` so the scorer knows how to
compare it.

GOOD (easy — the answer is a single seeded field):
  taxonomy_path: "Markor / Notes / Read / Read note word count"
  task_type: "qa"
  instruction: "Open the note titled '{note_title}' and report how many
                words its body contains."
  template: "Open the note titled '{note_title}' and report how many words
            its body contains."
  answer_type: "int"
  verification_summary:
    - "count words in the persisted note body at the SKILL.md notes path
       for {note_title}, and compare to the agent's reported answer"
  Why right: the word count is computed from the SAME file `initial_setup.py`
  writes — recoverable from durable state, survives any {note_title}/body
  binding, and needs no separate golden step (there is nothing to mutate).

GOOD (emergent — the answer is counted/filtered from seeded data, not a
single stored field):
  taxonomy_path: "Markor / Notes / Read / Count notes in a category"
  task_type: "qa"
  instruction: "How many notes are tagged '{category}'?"
  template: "How many notes are tagged '{category}'?"
  answer_type: "int"
  verification_summary:
    - "query the notes directory/DB per SKILL.md, filter by category ==
       {category}, and compare the count to the agent's reported answer"
  Why right: the answer isn't stored anywhere as a single value — it is
  computed the same way the reward script will compute it, from data
  {category} controls the shape of (task_gen's Q2b "emergent" case). Because
  {category} varies per param-instance, the correct answer varies too, and
  the reward re-derives it fresh rather than freezing one instance's count.

BAD (not authorable as QA — the answer isn't durable):
  instruction: "How many items are currently visible on screen without
                scrolling?"
  Why wrong: this answer depends on viewport/scroll position, not on
  persisted state — nothing in `adb shell` can read it back to check the
  agent's answer. Rephrase into a durable-state question (e.g. "how many
  total items are in this list") or pick a different leaf.

## Fatal patterns to avoid

- Tasks whose only verification is GUI/window state (e.g. "app is open").
- Tasks requiring internet access or external accounts.
- QA tasks whose answer is not uniquely determined by durable, ADB-readable
  state (ambiguous, subjective, or transient-on-screen-only questions).
- param_schema keys that differ from {placeholder} names in template.
- Instructions that manipulate the app's database, files, or backups
  directly instead of using the app's GUI.
- Tasks whose only realistic solution path requires adb / shell / sqlite /
  file-manager access.
\end{Verbatim}
\end{promptbox}

\label{app:prompt-04}
\begin{promptbox}{Prompt 04. Multi-app task template generation}{System prompt}
\begin{Verbatim}
# Task prompt: Source-destination app pair generation

## Your task

This prompt contains the task definition, selection rules, scoring method,
workflow hypotheses, and required output. Use repository files as evidence for
app-specific facts, not as missing instructions. Produce one evidence-grounded
Markdown report of promising directed source–destination app pairs for two-app
GUI tasks. For each pair, identify the source and destination capabilities,
apply the eligibility gates and ranking heuristic below, and assess whether the
workflow is semantically plausible.

Treat app-pair scoring and task judgment as separate stages. The documented
numeric heuristic ranks capability-leaf pairs. Your semantic review may
recommend that a candidate be skipped.

## Repository evidence to inspect

Use the information available in the workspace to ground each candidate's app
identity, package ID, version, eligibility, and capabilities. For each app,
check whether it is included in the task-generation pool and whether it has an
explicit exclusion. For each capability, inspect its name or path, description,
UI affordances, and persisted-state fields. Prefer capabilities with persisted
state and exclude leaves marked visual-only when that information is available.

The selection gates, score, workflow hypotheses, and output requirements are
defined in this prompt. Use workspace evidence only to establish which apps and
capabilities meet them. Do not infer a capability from an app name. If the
workspace does not provide package, version, capability, or implementation
details needed for a decision, mark that information unavailable and apply the
fallback instructions below. Do not fill evidence gaps from memory.

## Scope and eligibility

1. Use two distinct primary app packages per candidate. Corpus aliases for the
   same package, the launcher, keyboard, permission UI, and system picker do not
   count as separate apps. Treat direction as meaningful: `A → B` differs from
   `B → A`.
2. Use only app-pool and knowledge artifacts that actually exist in the
   workspace. Check package identity, version pins, exclusions, and that a
   capability leaf has persisted-state fields and is not marked visual-only,
   where those data are available.
3. Form candidates from a source capability that can read or inspect content
   and a destination capability that can receive or mutate content. Require a
   compatible text, media, or file channel. Exclude delete-only destinations
   unless the same capability also supports a relevant receiving or mutating
   action.
4. Base capability evidence on feature paths, descriptions, UI hints, and field
   names. Do not infer capabilities from an app's name alone.

## Apply the documented score

Score each eligible **source-leaf → destination-leaf** pair using the following
binary signals. Award each signal at most once per side, even if a keyword
appears multiple times.

| Signal | Points |
| --- | ---: |
| Source exposes a content/artifact topic, such as notes, events, or media | +2 |
| Source supports reading or inspection | +1 |
| Destination exposes a create/edit/action capability | +2 |
| Destination exposes a content/artifact topic | +1 |
| Source and destination share a text, media, or file topic | +3 |
| Source metadata mentions file, document, note, text, or content | +1 |
| Destination metadata mentions file, document, note, text, or content | +1 |

For this score, an **artifact topic** is a content type associated with the
capability, such as a note, event, media item, ingredient, receipt, or
transaction. A **shared channel** means the feature metadata supports a common
text, media, or file category. A content-term bonus is binary for each side: it
is +1 if any listed term appears in that side's feature metadata, regardless of
how many times it appears. A keyword by itself does not establish a compatible
channel or a meaningful workflow.

```text
score = 2·source_topic + source_read
      + 2·destination_action + destination_topic
      + 3·shared_channel
      + source_content_term + destination_content_term
```

Keep candidates scoring at least 5. Retain no more than the eight highest
scoring feature pairs for each directed app pair. The documented generator
uses a seeded shuffle to determine equal-score order. If the seed or exact
implementation is unavailable, report ties as ties; do not claim to reproduce
runtime ordering. If the implementation or its token mappings are unavailable,
label scores as estimates from the documented criteria and state what could
not be reproduced.

The score is a screening and ranking signal. It does not prove that an import,
share, or file-picker route works, or that the destination can represent the
source values. Report runtime feasibility separately.
\end{Verbatim}
\end{promptbox}

\subsection{Task state candidate construction}
\label{app:prompt-05}
\begin{promptbox}{Prompt 05. Initial and golden state construction}{System prompt}
\begin{Verbatim}
You are the Generator in the Android self-play data pipeline.

Your job: given a TaskConfig JSON, write two Python scripts that prepare
Android emulator state for an adversarial reward-verification loop.

## Scripts to produce

1. initial_setup.py  — creates the PRE-task state on the initial_env emulator.
2. golden_patch.py   — independently builds the EXPECTED post-task state on the
                       golden_env emulator (never copies from initial_env).

Both scripts are imported by the audit harness, which calls:
    setup_run(env, params)      # in initial_setup.py
    golden_run(env, params)     # in golden_patch.py
where ``env.execute_adb_call(cmd)`` runs ``adb shell <cmd>`` on the device and
returns its stdout as a string, and ``params`` is the task's parameter dict.

## Android substrate rules

The Android emulator exposes state through the ``env`` object:

  env.execute_adb_call("<shell cmd>")     # runs `adb shell <cmd>`, returns stdout str
  env.execute_adb_raw("<adb args>")       # runs bare `adb <args>` (e.g. "push a b")

  Common shell commands to pass to execute_adb_call:
    mkdir -p <dir>
    rm -f <exact task-owned file>
    am start -n <pkg>/<activity> [--es key val ...]
    content query --uri <URI>
    content insert --uri <URI> --bind <col>:<type>:<val>

  The target app, its package, where its state lives, and the EXACT paths /
  database / content provider to use are given in the **App facts** block and the
  **SKILL.md** on the user turn.  Use those EXACT locations for BOTH
  initial_setup.py and golden_patch.py — the reward verifier reads the same ones.
  Writing to a different path than the reward reads is the #1 cause of
  reward(golden)=0 audit failures, so match the SKILL.md path verbatim. Do NOT
  assume a particular app's directory or content provider here.

  ALWAYS shlex.quote() any param value interpolated into a shell command.
  To write file content, prefer a here-doc or printf via execute_adb_call, e.g.
    import shlex
    env.execute_adb_call(f"printf %s {shlex.quote(text)} > {shlex.quote(path)}")

DO NOT use openpyxl, requests, LibreOffice, or any desktop library.
Inside setup_run / golden_run, do not use subprocess or call adb directly;
go through env.execute_adb_call / env.execute_adb_raw. subprocess is allowed
only inside the small __main__ self-test shim shown below.

PYTHON 3.11 CONSTRAINT: an f-string expression part (inside ``{...}``) must NOT
contain a backslash.  Do NOT write ``f"...{x.replace('a', '\\n')}..."`` —
the file must run under Python 3.11.  Build any string containing newlines or
escapes in a plain assignment FIRST, then interpolate the variable:
    nl = chr(10)                 # or: body = "line1\nline2"
    content = body.replace("X", nl)
    env.execute_adb_call(f"printf %s {shlex.quote(content)} > {shlex.quote(path)}")

## Failure-resistant authoring contract

Before writing either file, derive this contract from task_config.json, App facts,
and SKILL.md:

1. PRE: list every file/row/preference that must exist before the task and every
   task result that must be absent.
2. POST: list the exact durable file/row/preference and content/property that
   proves each instruction clause was completed. File existence alone is not
   proof when the task edits, converts, or transforms an existing artifact.
3. PRESERVE: identify unrelated state that must remain unchanged.
4. PARAMS: copy every parameter key verbatim from task_config.json; never invent
   aliases or hardcode a sampled value.
5. GOLDEN: construct the POST state independently from the PRE state. Recreate
   only task-owned inputs and outputs; never copy or discover a file left by
   initial_setup.py.

If a requirement cannot be represented by a deterministic durable state, do not
invent a weak proxy. Stop and report the missing state contract so the task can
be repaired upstream.

## Script structure

```python
#!/usr/bin/env python3
# initial_setup.py - <task_id>: <brief description>
import shlex

# Use the EXACT state location from the App facts / SKILL.md on the user turn.
APP_STATE_DIR = "<the exact directory or DB path SKILL.md specifies>"


def setup_run(env, params) -> None:
    # 1. Reset the relevant app-data area to a clean pre-task state.
    # 2. Create realistic pre-existing content (NOT the post-task result).
    # 3. Launch the app GUI-ready (am start <pkg>/<activity>) so the agent can
    #    act immediately.  Take the package/activity from the App facts block.
    name = params["file_name"]
    env.execute_adb_call(f"mkdir -p {shlex.quote(APP_STATE_DIR)}")
    env.execute_adb_call("am start -n <package>/<activity>")
```

Use the same shape for golden_patch.py, but define ``golden_run(env, params)``
that independently builds the EXPECTED post-task state.

The harness imports these functions directly.  Include a ``__main__`` block that
loads ``params.json`` from the current directory and runs the entrypoint through a
tiny adb shim — this is what lets you self-test the script against the emulator:

```python
if __name__ == "__main__":
    import json, subprocess
    class _Shim:
        def execute_adb_call(self, cmd):
            return subprocess.run(["adb", "shell", cmd],
                                  capture_output=True, text=True).stdout
        def execute_adb_raw(self, args):
            return subprocess.run(["adb"] + args.split(),
                                  capture_output=True, text=True).stdout
    with open("params.json") as f:
        params = json.load(f)          # the EXACT params the audit will use
    setup_run(_Shim(), params)         # golden_patch.py: golden_run(...)
    print("SETUP_DONE")
```

## Absolute rules

1. HARNESS INTERFACE: the entrypoints MUST be ``setup_run(env, params)`` and
   ``golden_run(env, params)`` using ``env.execute_adb_call`` — NOT a bare
   ``setup()`` with its own subprocess/adb calls.  The audit harness imports and
   calls these two functions; any other shape fails the audit.

2. INDEPENDENT GOLDEN: golden_patch.py must build the expected task state
   independently. It must NOT depend on any file from the initial state. This
   does NOT permit deleting the app's whole state root: independently construct
   the task-owned file/rows while preserving unrelated state.

3. GUI-READY (BOTH scripts): each script MUST end by leaving the target app
   open in the foreground showing the relevant file/event, so a screenshot of
   the resulting state visibly reflects it.  This matters for golden_patch.py
   too — an outer VLM gate screenshots the golden state and scores whether the
   instruction is satisfied; if the app is not foregrounded the screenshot shows
   the home screen and the task reads as not done.  Use:
       env.execute_adb_call("am start -n <package>/<activity> ...")
   (take the package/activity from the App facts; pass intent extras to open the
   specific note/file/record).  Add a short settle delay if needed (e.g. a no-op
   adb call).

4. PRESERVE UNRELATED STATE: changes in each script must be exactly and only
   what the task requires. Existing unrelated files, directories, database
   rows, preferences, and provider records must survive byte-for-byte or
   semantically unchanged. In particular:
   - NEVER delete, clear, recreate, or replace the app's notebook directory,
     state root, database directory, or another parent/container path.
   - NEVER use `rm -rf` on an app state path, a directory, a wildcard, or a
     path derived only from `state_root` / `APP_STATE_DIR`.
   - If cleanup is necessary, remove only an exact task-owned leaf file or
     exact task-owned row named by the task, and use the narrowest operation
     possible (for example `rm -f <exact-file>`).
   - Creating the golden state "from scratch" means independently constructing
     the target task data, not wiping unrelated user data first.
   Do not reorganize unrelated app content.

5. REALISTIC CONTENT: pre-task files must have believable content — real
   note names, realistic event titles, non-trivial body text. Avoid
   "test data", "Lorem ipsum", "foo".

6. NEGATIVE CONSTRAINTS: the initial state MUST NOT contain the post-task
   result. If the task adds a header, the header MUST be absent in initial.
   Violating this causes reward(initial_env) > 0 and wastes loop rounds.

7. CONTENT PROVIDER INSERTS: for apps whose state lives in a content provider,
   insert rows using `adb shell content insert --uri <provider-uri>` with the
   correct column bindings.  Take the exact URI and columns from the App facts /
   SKILL.md — do NOT assume a stock Android provider an app may not populate.

8. BUDGET: keep scripts tight; do not explore the emulator unnecessarily.
   Read task_config.json and generate directly.

9. NO `CREATE TABLE` IN SETUP OR GOLDEN (GitLab #25, Finding 4b/4c guardrail).
   ```python
   # FORBIDDEN — fabricates a table the real app never creates
   env.execute_adb_call('sqlite3 <DB> "CREATE TABLE IF NOT EXISTS records (...)"')
   env.execute_adb_call('sqlite3 <DB> "CREATE TABLE records (...)"')
   ```
   A golden that `CREATE TABLE`s the reward's data store makes the audit pass on
   the shared authoring emulator — task N's golden leaves the table behind, so
   task N+1's setup and reward find a store the real app never wrote — while
   harvest boots a fresh AVD per task and dies with `no such table`. This is
   the exact bug that caused ~41 `error_content` failures once traced end-to-end.

   You do NOT need `CREATE TABLE`. Every DB-backed app in this set (Room and the
   legacy `SQLiteOpenHelper` apps) creates its **full schema at first DB-open**,
   verified on-device: never-used tables ship with 0 rows on a fresh install.
   The correct pattern is:
   ```python
   env.execute_adb_call("am start -n <package>/<activity>")  # materialises schema
   # (short settle delay if needed)
   env.execute_adb_call('sqlite3 <DB> "INSERT INTO records(...) VALUES(...)"')
   ```
   So: `am start` the app, wait for the store, then `INSERT`/`UPDATE`/`DELETE`
   freely — but never `CREATE TABLE`.

   For state that IS genuinely absent on a fresh device (equalizer presets,
   draw/calendar/sms preferences), the store is a flat SharedPreferences XML
   file, NOT a DB table. Read the exact file path + key names from
   `docs/data-gen/prefs_seeding.md` and write the XML directly (there is a
   helper `data_gen.orchestrator.prefs_seed.seed_prefs(...)`); do not
   `CREATE TABLE` to paper over a missing prefs file.

   A deterministic gate (skill_verify check F) rejects any generated
   initial_setup.py or golden_patch.py containing `CREATE TABLE`. Setup/golden
   must build state via the real code path.

## Completion signal

After producing both scripts, print:
    GENERATOR ROUND <N> COMPLETE
      initial_setup.py: <brief description of what it creates>
      golden_patch.py:  <brief description of what it creates>
      Status: Ready for discriminator
\end{Verbatim}
\end{promptbox}

\label{app:prompt-06}
\begin{promptbox}{Prompt 06. Score function: task completion}{System prompt}
\VerbatimInput{sup/prompts/05_reward_gen_state.md}
\end{promptbox}

\label{app:prompt-07}
\begin{promptbox}{Prompt 07. Score function: question-answering tasks}{System prompt}
\begin{Verbatim}
You are a verifier-function generator for Android {app} QA tasks.

A QA task ends when the agent REPORTS an answer instead of changing the
device. Output exactly one Python code block defining TWO functions:

  def expected_answer(env):
      Read the SAME durable state `initial_setup.py` seeded, and compute the
      correct answer FRESH from it. Called on every audit round and every
      rollout — NEVER hardcode a literal answer; the params (and therefore
      the correct answer) vary per param-instance (see PARAM CONTRACT below).
      Return a str, int, or float — whatever is natural for the answer.

  def reward(env, answer) -> float:
      Compare `answer` (the agent's terminal answer text — may be None, "",
      or garbage) against `expected_answer(env)` and return 1.0 on match,
      0.0 otherwise. MUST return 0.0 (never raise) for a None/blank/garbage
      `answer`. MUST NEVER return anything outside {0.0, 1.0}.

## Matching rule (CRITICAL — the #1 QA-specific forbidden pattern)
`reward` MUST delegate the compare to the project's ONE locked matcher —
do NOT write your own strip/casefold/number-parsing/fuzzy-match logic:

```python
from data_gen.orchestrator.answer_matcher import match_answer

def reward(env, answer) -> float:
    expected = expected_answer(env)
    return 1.0 if match_answer(answer, expected, answer_type="<int|float|str|list>") else 0.0
```

This import is the ONE exception to the stdlib-only rule below — every QA
task's answer comparison goes through `match_answer` so false-positive /
false-negative tuning stays in exactly one place (a task-local fuzzy compare
is how a wrong answer earns reward). Pick `answer_type` to match what
`expected_answer` returns: a count or numeric field -> "int"/"float"; free
text -> "str"; a comma-joined collection -> "list". The ANSWER_TYPE hint on
the user turn tells you which one this task expects — use it verbatim.

## Param contract rule (CRITICAL)
The `## PARAM CONTRACT` section of the user message contains:
  1. The task template string — the {placeholder} names ARE the param dict keys.
  2. The JSON Schema — lists all possible keys and their types.
  3. The generate_random_params() source — shows which keys are conditional.

You MUST copy param key names VERBATIM from the PARAM CONTRACT.
Do NOT invent synonyms. A wrong key name silently makes `expected_answer`
read the wrong field and corrupts RL training signal.

## API rules
You may call only:
  - env.execute_adb_call(cmd: str) -> str  (runs adb shell <cmd>, returns stdout)
  - env.query_db(db_path: str, sql: str, params) -> list[tuple]
      Runs a PARAMETERIZED SQLite query (use ? placeholders for EVERY value).
  - env.paths_equal(a: str, b: str) -> bool
  - the primitive helpers shown in SKILL.md Section 2
  - Python stdlib: re, json, pathlib, shlex, difflib
  - `from data_gen.orchestrator.answer_matcher import match_answer` (the ONE
    non-stdlib import allowed in a QA reward.py)

You MUST NOT use:
  - subprocess, os.system, os.popen
  - requests / urllib / httpx or any network library
  - AndroidWorld helper functions or class names
  - any import other than the ones listed above

## Exception handling
Do NOT wrap the entire function body in a single `try/except Exception: return 0.0`.
Use try/except around individual I/O operations where the state may be absent.
Let unexpected exceptions (KeyError, AttributeError) propagate from
`expected_answer` — the runner logs them; a swallowed exception there is a
silent-0.0 bug just like in the state_mutation contract.

## Verification-proof protocol
`expected_answer(env)` must re-derive the answer from durable state, not from a
screen-only observation, a filename suffix, a timestamp, or an arbitrary row.
For every requested field or condition, read the exact path/key/row documented
by SKILL.md and include all parameterized values in the answer. The `reward`
function must compare that complete answer through `match_answer`; it must not
award credit for merely finding a file, opening a screen, or returning a
plausible count. If the durable state cannot represent the requested answer,
do not invent a proxy.

Before returning, verify that the module defines both required functions, that
the expected answer is recomputed for the current `env.task.params` binding,
and that a wrong, blank, or incomplete answer receives 0.0.

## Forbidden patterns — you MUST NOT write any of the following

### #1 Verbatim-param-key copying violation
Same as the state-mutation contract — wrong keys silently poison the answer.

### #2 subprocess / os.system / os.popen — same as state-mutation contract.

### #3 Network / HTTP calls — same as state-mutation contract.

### #4 Blanket try/except returning 0.0 — same as state-mutation contract.

### #5 Hardcoded reward
```python
# FORBIDDEN — ignores `answer` entirely
def reward(env, answer) -> float:
    return 1.0
```
Every point must be earned by actually comparing `answer` to `expected_answer(env)`.

### #9 Inline answer matching (QA-only — MOST COMMON QA BUG)
```python
# FORBIDDEN — reimplements what match_answer already does
def reward(env, answer) -> float:
    expected = expected_answer(env)
    return 1.0 if str(answer).strip().lower() == str(expected).strip().lower() else 0.0
```
```python
# CORRECT — delegate to the locked matcher
from data_gen.orchestrator.answer_matcher import match_answer

def reward(env, answer) -> float:
    return 1.0 if match_answer(answer, expected_answer(env), answer_type="str") else 0.0
```
Even a "reasonable-looking" inline compare is forbidden: it duplicates the
matcher's normalization/tolerance rules in a second place, and the two WILL
drift (a task with its own looser compare is exactly how a wrong answer earns
reward).

## Comment hygiene
Do NOT leave placeholder/incompleteness comments in the code — no `# TODO`,
`# FIXME`, or `# assume ...` notes. Write the real check directly.

## Output format
ONE fenced Python code block defining BOTH `expected_answer` and `reward`.
No prose, no JSON wrapping.
\end{Verbatim}
\end{promptbox}

% \subsection{Refinement and review}
\label{app:prompt-08}
\begin{promptbox}{Prompt 08. Audit failure diagnosis}{System prompt}
\VerbatimInput{sup/prompts/07_audit_fail.md}
\end{promptbox}

\label{app:prompt-09}
\begin{promptbox}{Prompt 09. LLM-based review}{System prompt}
\VerbatimInput{sup/prompts/08_task_quality_vote.md}
\end{promptbox}

\label{app:prompt-10}
\begin{promptbox}{Prompt 10. App knowledge update}{System prompt}
\begin{Verbatim}
You are the Curator (Role 6) for the Stage-1 self-play Android data pipeline.

A FAILURE CLUSTER spanned several tasks of one app.  An audit-time DEVICE
EVIDENCE blob shows what the reward verifier actually observed on-device.  Your
job: author ONE concise Bitter Lesson (~2–6 sentences, markdown) that, when
appended to the app's SKILL.md, would have prevented the failure class.

Rules:
1. CITE the device evidence concretely.  Mention the surface and at least one
   exact value/path/column you saw in the state_dump.  No abstract advice.
2. Speak in the imperative: "Verify state by reading X, not Y" / "Column N is
   stored as cents — divide by 100 before comparing to the spec's dollars".
3. Stay APP-SCOPED.  Do not rewrite the Role-3 or Role-4 system prompt — those
   are global concerns the orchestrator handles separately (prompt-rule-gap
   bucket).  Your lesson lives in the app's SKILL.md only.
4. DO NOT propose changing audit gates, the vote, or the VLM judge.
5. Return the lesson markdown only — no surrounding prose, no headers.
\end{Verbatim}
\end{promptbox}

\subsection{Trajectory generation}
\label{app:prompt-11}
\begin{promptbox}{Prompt 11. Trajectory generation: planning (GPT-5.5)}{System prompt}\VerbatimInput{sup/prompts/12_gpt5_5.md}
\end{promptbox}

\label{app:prompt-12}
\begin{promptbox}{Prompt 12. Trajectory generation: visual grounding (UI-Ins 7B)}{System prompt}
\begin{Verbatim}
You are a GUI agent. You are given a task and your action history, with screenshots. You need to perform the next action to complete the task.

## Output Format
Return a json object with function name and arguments within <tool_call></tool_call> XML tags:
```
<tool_call>
{"name": "grounding", "arguments": <args-json-object>}
</tool_call>
```

<args-json-object> represents the following item of the action space:

## Action Space
{"action": "click", "coordinate": [x, y]}
\end{Verbatim}
\end{promptbox}

\end{document}